\documentclass[10pt,twocolumn,letterpaper]{article}

\usepackage{paperstyle}

\usepackage{pifont}
\newcommand{\cmark}{\ding{51}}
\newcommand{\xmark}{\ding{55}}
\usepackage{colortbl}
\usepackage{tabularx}
\newcolumntype{Y}{>{\centering\arraybackslash}X}
\definecolor{oursbg}{RGB}{226,240,217}
\newcommand{\ours}{}
\newcommand{\oursgreen}{\rowcolor{oursbg}}
\definecolor{ablworse}{RGB}{192,40,40}
\definecolor{ablbetter}{RGB}{30,125,60}
\newcommand{\deltasize}{\fontsize{5}{6}\selectfont}
\newcommand{\worse}[1]{\,{\deltasize\color{ablworse}$-$#1}}
\newcommand{\better}[1]{\,{\deltasize\color{ablbetter}$+$#1}}
\newcommand{\tablestyle}{\setlength{\aboverulesep}{0pt}\setlength{\belowrulesep}{0pt}\renewcommand{\arraystretch}{1.15}}
\definecolor{linkblue}{rgb}{0.21,0.49,0.74}
\usepackage[pagebackref,breaklinks,colorlinks,allcolors=linkblue]{hyperref}

\title{Vision-Language Identity Reranking for Text-to-Image Person Retrieval}

\author{Jiayi Ni \quad Zac Wang \quad Cheng-Yen Yang \quad Sujit Biswas \quad Zheng Liu \quad Roopa Prabhu\\
NVIDIA}

\begin{document}
\maketitle
\begin{abstract}
Text-to-image person retrieval (TIPR) searches a gallery for every image of a person described in natural language.
A description is written from a single image, so other views of the person may hide some described attributes.
Most rerankers, including recent ones built on vision-language models (VLMs), score each candidate independently and can rank such views below look-alikes.
Even for a fine-tuned VLM reranker, an oracle that gives every view of the described person its best-matching view's score raises mAP by 10.7--16.1 points.
To address this problem, we propose \underline{\textbf{V}}ision-\underline{\textbf{L}}anguage \underline{\textbf{I}}dentity \underline{\textbf{R}}eranking (VLIR), which jointly learns cross-modal matching and intra-modal identity association within a single VLM.
From the same visual tokens, the VLM produces a query-dependent match score and, through a linear head, a query-independent identity embedding.
Identity-conditioned pooling then uses these embeddings to propagate the score of the best-matching view to candidates that likely show the same person, while preserving the top-ranked candidate.
Since these embeddings are computed offline, we further propose an efficient variant that lets the VLM score only the top candidates and the pooling rank the rest.
Experiments on CUHK-PEDES, ICFG-PEDES and RSTPReid show that VLIR surpasses existing methods in R@1 and mAP, including those with ReID-domain pre-training, and its efficient variant can outperform the fine-tuned VLM reranker on all 100 candidates in both metrics at a fraction of its GPU time.
\end{abstract}

\section{Introduction}
\label{sec:intro}

\begin{figure}[t]
  \centering
  \includegraphics[width=0.9\linewidth]{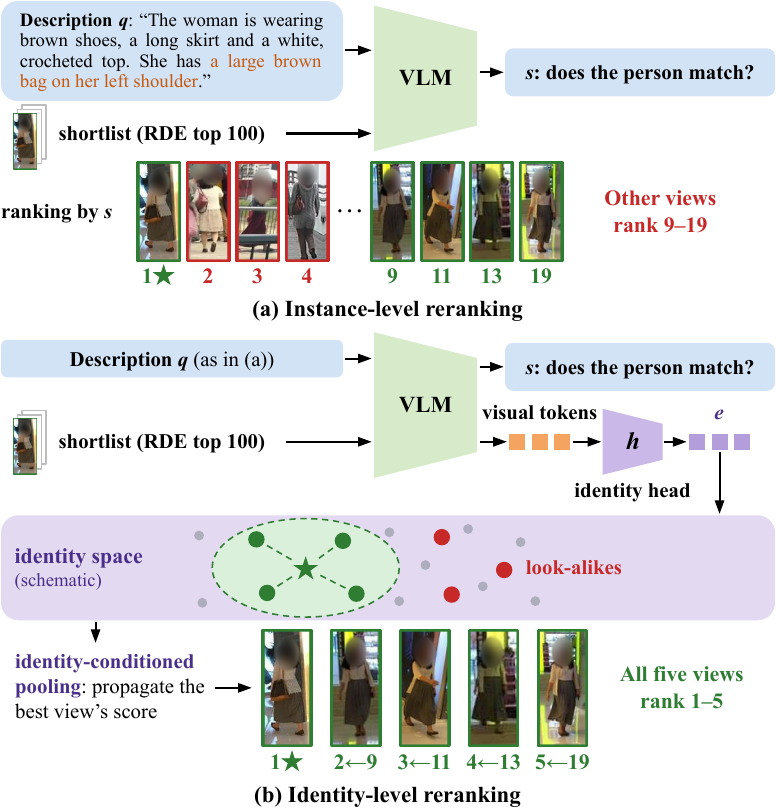}
  \caption{Instance-level versus identity-level reranking on CUHK-PEDES.
  (a) The VLM reranker alone ranks the described view ($\bigstar$) first and the person's other views at 9--19.
  (b) VLIR propagates the best view's score through identity and ranks all five views 1--5.
  Faces in all figures are blurred for privacy.}
  \label{fig:teaser}
\end{figure}

In text-to-image person retrieval (TIPR)~\cite{li2017person,ding2021semantically,zhu2021dssl}, the query is a natural language description of a person, and every gallery image of that person is relevant.
The task requires distinguishing similarly dressed individuals while recognizing the same person across changes in viewpoint, pose and occlusion~\cite{ye2022deep,zou2026tackling}.
A description, however, is typically grounded in a single image, so other views of the same person may hide some of the attributes it describes.
Thus, a key challenge in TIPR is to connect the description to visible evidence while associating images of the same person.

Recent TIPR methods improve cross-modal matching~\cite{jiang2023cross,bai2023rasa,qin2024noisy,jiang2025modeling,li2026quota}, and those using vision-language models (VLMs)~\cite{liu2023visual,wang2024qwen2vl,bai2025qwen3vl} further strengthen attribute reasoning by refining the query~\cite{qin2025human} or mining visual attributes~\cite{zou2026tackling}.
However, stronger attribute reasoning does not necessarily resolve the challenge of retrieving all views of a person.
CECA~\cite{zou2026tackling}, for example, reports a competitive R@1 but identifies inter-view variation as limiting its mAP, since attribute reasoning can amplify view-specific differences.
This observation highlights a tension between matching the attributes visible in one image and recovering every image of the person.

Cross-encoder rerankers~\cite{nogueira2019passage,li2021align,bai2023rasa}, including recent VLM rerankers~\cite{lin2025mmembed,zhang2026supervised,li2026qwen3vl}, refine the top candidates of a retriever, most often by scoring each pair independently.
Generic VLM rerankers typically assess relevance instance by instance, whereas TIPR defines relevance by identity.
To examine whether stronger pairwise matching resolves this tension, we fine-tune a VLM reranker for TIPR.
It already surpasses the published methods without ReID-domain pre-training in R@1 and mAP.
Even this reranker, however, can rank the described person's other views below people who visibly match the description, as shown in \cref{fig:teaser}(a).
If every view of the person received its best-matching view's score, as in a best-view oracle with ground-truth identities, mAP would rise by 10.7--25.1 points across five matching models, including 10.7--16.1 for this reranker.
Closing this gap calls for propagating the evidence of a strongly matching view to the person's other views.

We address this challenge with \underline{\textbf{V}}ision-\underline{\textbf{L}}anguage \underline{\textbf{I}}dentity \underline{\textbf{R}}eranking (VLIR), which jointly learns description-image matching and visual identity association within a single VLM.
For each candidate, the VLM produces a query-dependent match score and a query-independent identity embedding from the same visual tokens.
Identity-conditioned pooling then uses the identity embeddings to propagate the score of the best-matching view to candidates that likely show the same person.
As shown in \cref{fig:teaser}(b), this enables a strongly matching view to support relevant views with hidden attributes, while keeping the top-ranked candidate in place by construction.

The query independence of identity association also enables efficient inference.
Gallery identity embeddings are computed offline, allowing the VLM to score only a small subset of candidates while supporting additional views through identity-conditioned pooling.
On CUHK-PEDES, for example, scoring only the top 10 of the 100 candidates reduces VLM GPU time by approximately $9.5\times$.
The resulting 81.14 mAP stays close to the 82.46 obtained with all 100 candidates and above the 74.58 of the VLM reranker alone on all 100.
Our contributions are as follows:
\begin{itemize}
    \item We identify the mismatch between view-specific descriptions and person-level relevance as a limitation of instance-level reranking, and quantify the potential gains from identity association with a best-view oracle.
    \item We introduce VLIR, which jointly learns query-dependent match scores and query-independent identity embeddings in one VLM and uses identity-conditioned pooling to recover additional relevant views while preserving the top-ranked candidate.
    \item We evaluate VLIR on three benchmarks. It outperforms the compared methods in R@1 and mAP, including those with ReID-domain pre-training. It leads in both metrics across datasets and on a second VLM, and its efficient variant can outperform the VLM reranker alone on all 100 candidates in both metrics at a fraction of its GPU time.
\end{itemize}

\section{Related Work}
\label{sec:related}

\noindent\textbf{Text-to-image person retrieval.}
Most TIPR methods~\cite{jiang2023cross,cao2024empirical,bai2023rasa} build on vision-language pre-training such as CLIP~\cite{radford2021learning}, \mbox{ALBEF}~\cite{li2021align} and BLIP~\cite{li2022blip}.
They improve the alignment of descriptions and images through implicit relation reasoning~\cite{jiang2023cross}, fine-grained correspondence~\cite{yan2023clip,lin2024cross,zuo2024ufinebench,zuo2026achieving,qi2025granularity,li2026quota}, attribute-aware objectives~\cite{ergasti2025mars} or training-free calibration~\cite{kang2025calibclip}.
Person-centric pre-training adds synthetic image-text pairs with attribute labels~\cite{yang2023towards} or person images with VLM-generated captions~\cite{tan2024harnessing,jiang2025modeling,ye2026generative}.
To handle imperfect correspondence, RDE~\cite{qin2024noisy} identifies noisy image-text pairs, and the matching loss of RaSa~\cite{bai2023rasa} rarely includes weak positives, descriptions paired with another image of the same person that may hide described attributes.
IRRA~\cite{jiang2023cross} adds identity supervision to structure the shared image-text embedding space.
These three methods act on training pairs.
We study partial correspondence at test time, where the annotation is accurate but an image of the described person hides some described attributes and ranks below look-alikes.
Beyond generating captions, recent methods also use VLMs in retrieval.
ICL~\cite{qin2025human} fine-tunes a VLM to judge the top candidates in rank order until one matches the description, refines the query with its answers about that match, and reranks the gallery with the retriever.
CECA~\cite{zou2026tackling} mines visual attributes through dialogues with a VLM and fuses them with the image features.
Both primarily improve the cross-modal matching used for retrieval by refining the query or augmenting image features.
VLIR instead uses the VLM itself to score each candidate against the unchanged description and learns identity embeddings to propagate matching evidence across a person's views.

\noindent\textbf{Cross-encoder and VLM rerankers.}
Retrieve-and-rerank pipelines rescore the top candidates of a retriever with a cross-encoder~\cite{nogueira2019passage,nogueira2020document,zhuang2023rankt5,ma2024fine,zhang2025qwen3,li2021align,li2022blip,geigle2022retrieve,bai2023rasa}.
Recent VLM rerankers score each candidate on its own~\cite{lin2025mmembed,zhang2026supervised,zhu2026freeret}, process candidates jointly~\cite{xu2025mmr5,zhu2025retrv,sun2026very}, or learn both~\cite{liu2025lamra,gu2026unime}.
Qwen3-VL-Reranker~\cite{li2026qwen3vl} scores each query-candidate pair by the logits of a yes-or-no answer, and RankVideo~\cite{skow2026rankvideo} adds a ranking loss over groups with a single labeled positive.
To our knowledge, these rerankers target universal, video or document retrieval, not a task in which every image of one person is relevant.
Within TIPR, RICA~\cite{bai2026rica} also reranks the top candidates, and \mbox{SA-Person}~\cite{xu2025saperson} does so with a training-free VLM that reads their scene images, which the standard benchmarks do not provide.
VLIR's VLM reranker is pointwise, but it is fine-tuned with multiple views of the described person as positives and learns an identity embedding that relates the candidates at test time.

\noindent\textbf{Relations among candidates.}
Query expansion~\cite{chum2007total} refines a ranking by re-querying with the top results, and diffusion~\cite{zhou2003ranking,iscen2017efficient} propagates scores over a graph of the data.
In person re-identification, \mbox{k-reciprocal} encoding~\cite{zhong2017re} re-ranks by the overlap of mutual neighbors, and GCR~\cite{zhang2022graph} propagates features over kNN graphs.
These methods relate the candidates through the retriever's features and can change the top-ranked candidate.
VLIR instead learns a query-independent identity embedding with a linear head on the visual tokens of the VLM that scores relevance, and its pooling propagates the score of the best-matching view to the views that likely show the same person while keeping the top candidate in place.
We discuss the concurrent RIVA~\cite{wang2026riva} in \cref{sec:concurrent} of the supplementary material.

\section{Methodology}
\label{sec:method}

\begin{figure*}[t]
  \centering
  \includegraphics[width=0.95\linewidth]{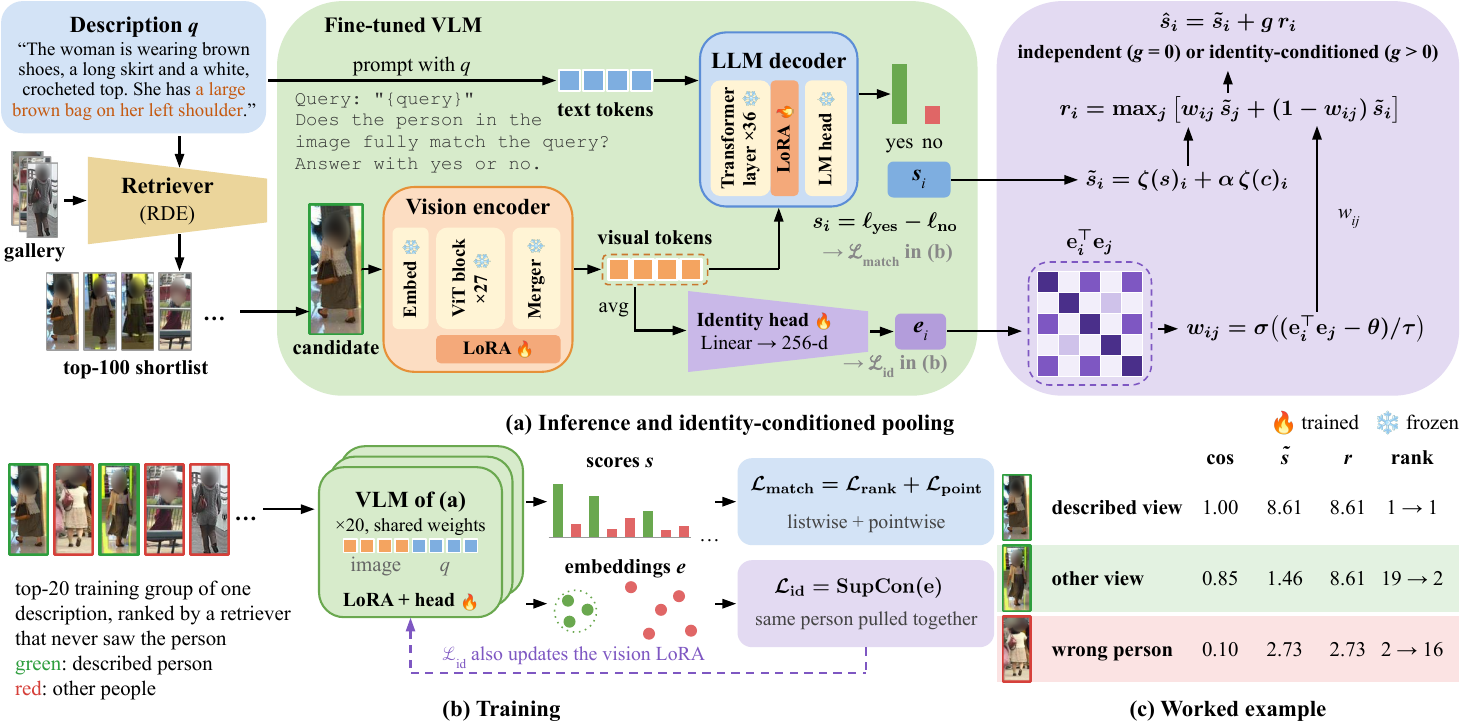}
  \caption{Overview of VLIR.
  (a) The VLM scores each candidate ($s_i$) and embeds its identity ($\mathbf{e}_i$), and the pooling propagates the fused score of each person's best view to their other views.
  (b) Fine-tuning with $\mathcal{L}_{\mathrm{match}}$ and $\mathcal{L}_{\mathrm{id}}$ on groups of 20 candidates.
  (c) The candidates of \cref{fig:teaser} with the cosine of their identity embeddings to the described view, ranked by $s_i$ and by the pooled score alone.}
  \label{fig:overview}
\end{figure*}

\subsection{Problem Formulation}
\label{sec:problem}

Given a description $q$, TIPR ranks a gallery $\mathcal{G}=\{(v_n,y_n)\}_{n=1}^{N}$, where $v_n$ is a pedestrian image and $y_n\in\{1,\dots,C\}$ is the identity label of the person it shows.
Each description $q$ is written for one gallery image $v_q^\star$~\cite{li2017person,bai2023rasa}, which we call its source view, and $y_q$ denotes the identity label of $v_q^\star$, \ie, the person that $q$ describes.
Following the standard evaluation protocol~\cite{li2017person,jiang2023cross}, an image $v_n$ is relevant to $q$ when it shows this person,
\begin{equation}
  \mathrm{rel}(q,v_n)=\mathbb{I}\left[\,y_n=y_q\,\right].
  \label{eq:relevance}
\end{equation}
A first-stage retriever with text encoder $f_{\mathrm{t}}$ and image encoder $f_{\mathrm{v}}$ scores every gallery image by the cosine similarity $c(q,v)=\cos\big(f_{\mathrm{t}}(q),f_{\mathrm{v}}(v)\big)$ and passes its top $K$ to a reranker,
\begin{equation}
  \mathcal{C}_q=\operatorname*{Top-\mathit{K}}_{v\in\mathcal{G}}\,c(q,v).
  \label{eq:shortlist}
\end{equation}
The reranker assigns every candidate $v_i\in\mathcal{C}_q$ a score $s_i=s(q,v_i)$ and reorders $\mathcal{C}_q$, while the images outside $\mathcal{C}_q$ keep the order of the retriever.
By the probability ranking principle~\cite{robertson1977probability}, ordering the candidates by their probability of relevance given the evidence that the reranker uses maximizes the expected precision at every cutoff.

\noindent\textbf{Partial correspondence.}
Relevance in \cref{eq:relevance} is defined at the level of identities, whereas a description is grounded in a single image.
Let $\mathcal{A}(q)$ be the set of attributes that $q$ states and $\mathcal{V}(v)$ the set of attributes visible in an image $v$.
Since a description is written from its source view, $\mathcal{A}(q)\subseteq\mathcal{V}(v_q^\star)$.
Attribute visibility, however, is view-dependent, so another image of the same person can hide part of the description.
We say that $q$ and an image $v$ are in \emph{partial correspondence} when
\begin{equation}
  \mathrm{rel}(q,v)=1\quad\text{and}\quad\mathcal{A}(q)\not\subseteq\mathcal{V}(v),
  \label{eq:partial}
\end{equation}
\ie, when $v$ shows the described person but only part of what $q$ describes.
Unlike noisy correspondence~\cite{qin2024noisy}, where a text is under- or false-correlated with its paired image, partial correspondence arises from intra-identity variation.

\subsection{Training Data}
\label{sec:groups}
We fine-tune the VLM on groups of candidates ranked by a retriever, which supply hard negatives as in other VLM rerankers~\cite{zhang2026supervised,li2026qwen3vl,skow2026rankvideo}.
Following stacked generalization~\cite{wolpert1992stacked}, the training identities are split into two halves, and an RDE~\cite{qin2024noisy} is trained on each half.
Each retriever ranks the descriptions of the other half, whose people it never saw in training.
For CUHK-PEDES~\cite{li2017person} and RSTPReid~\cite{zhu2021dssl}, we divide each half at random into sub-galleries with as many identities as the official validation split, and all images of an identity stay in the same sub-gallery.
ICFG-PEDES~\cite{ding2021semantically} has no validation split, so each of its halves forms a single gallery.
For each description $q$, the retriever scores all images in the gallery of the described person, and the $G=20$ images with the highest scores form the group $\mathcal{B}_q$, as shown in \cref{fig:overview}(b).
Following the person-level relevance of \cref{eq:relevance}, every image of $y_q$ in the group is a positive, and the other images, often people in similar clothing, are hard negatives.
Descriptions whose group contains no positive or no negative are discarded.

\subsection{VLM Reranker for Cross-Modal Matching}
\label{sec:reranker}

\noindent\textbf{Match score.}
Following pointwise VLM rerankers~\cite{zhang2026supervised,li2026qwen3vl,skow2026rankvideo}, the VLM is asked whether the person in each candidate image fully matches the description and answers \emph{yes} or \emph{no}, as shown in \cref{fig:overview}(a).
The match score is the log-odds of the answer, $s(q,v)=\ell_{\mathrm{yes}}-\ell_{\mathrm{no}}$, where $\ell_t$ is the logit of token $t$ at the answer position, so that the sigmoid $\sigma(s)$ is the probability of \emph{yes} against \emph{no}.
\Cref{sec:impl} in the supplementary material gives the full prompt and additional details.

\noindent\textbf{Match loss.}
Let $p_i$ be the softmax of the scores over the group $\mathcal{B}_q$, whose positives and negatives are $\mathcal{P}_q$ and $\mathcal{N}_q$.
The listwise term is the multi-positive form of InfoNCE~\cite{oord2018representation,miech2020end},
\begin{equation}
  \mathcal{L}_{\mathrm{rank}}=-\log\sum_{i\in\mathcal{P}_q}p_i=\log\sum_{j\in\mathcal{B}_q}e^{s_j}-\log\sum_{j\in\mathcal{P}_q}e^{s_j}.
  \label{eq:rank}
\end{equation}
Each term of \cref{eq:rank} is a log-sum-exp, whose derivative is the softmax over its own set, so the gradient with respect to a score is
\begin{equation}
  \frac{\partial\mathcal{L}_{\mathrm{rank}}}{\partial s_i}=p_i-\mathbb{I}\left[i\in\mathcal{P}_q\right]\frac{p_i}{\sum_{j\in\mathcal{P}_q}p_j}.
  \label{eq:rank-grad}
\end{equation}
On a negative, it equals $p_i$, so the loss focuses on the look-alikes that the reranker confuses with the described person.
On the positives, it vanishes once they hold all the probability mass, regardless of how this mass is distributed among them, so a view that hides described attributes is not forced above every negative.
The gradient on a positive is also proportional to its own $p_i$, so a view with a lower score receives a weaker gradient than the other views of its person.
To train every view, we add a class-balanced binary term, similar to the pointwise objectives of VLM rerankers~\cite{zhang2026supervised,li2026qwen3vl,skow2026rankvideo},
\begin{equation}
  \mathcal{L}_{\mathrm{point}}=\frac{1}{2}\big[\mathbb{E}_{i\in\mathcal{P}_q}\mathrm{BCE}(\sigma(s_i),1)+\mathbb{E}_{i\in\mathcal{N}_q}\mathrm{BCE}(\sigma(s_i),0)\big],
  \label{eq:point}
\end{equation}
where $\mathbb{E}_{i\in\mathcal{S}}$ is the mean over a set $\mathcal{S}$ and $\mathrm{BCE}$ is the binary cross-entropy.
The match loss is $\mathcal{L}_{\mathrm{match}}=\mathcal{L}_{\mathrm{rank}}+\mathcal{L}_{\mathrm{point}}$.
We adapt the language model and all blocks of the vision encoder with LoRA~\cite{hu2022lora}, so that the visual tokens become sensitive to the fine-grained attributes of the descriptions.

\subsection{Identity Head for Intra-Modal Association}
\label{sec:identity}

The pointwise match score $s$ uses only $q$ and $v$, so it can at best rank the candidates by $P(\mathrm{rel}=1\mid q,v)$ and cannot use the evidence of the other candidates.
An image in partial correspondence with $q$ can thus score below an image of a different person that shows every described attribute.
Recovering such an image through a matching view of the same person requires judging whether two images show the same person.
We propose to learn this intra-modal judgment in the same VLM, with a linear identity head that maps the visual tokens of each image to an identity embedding.

\noindent\textbf{Identity embedding.}
We define $\mathbf{e}_n={(\mathbf{W}\bar{\mathbf{z}}_n+\mathbf{b})/\|\mathbf{W}\bar{\mathbf{z}}_n+\mathbf{b}\|_2}\in\mathbb{R}^{256}$ as the identity embedding of image $v_n$.
Here $(\mathbf{W},\mathbf{b})$ is a linear head, and $\bar{\mathbf{z}}_n={\sum_{t=1}^{T_n}\mathbf{z}_{n,t}/T_n}$ is the mean of the merged visual tokens $\{\mathbf{z}_{n,t}\}_{t=1}^{T_n}$ that the vision encoder passes to the language model.

\noindent\textbf{Identity loss.}
The identity embedding is trained in the same fine-tuning run with a supervised contrastive loss~\cite{khosla2020supervised} computed within each group $\mathcal{B}_q$.
For an image $i$ of the group, let $\mathcal{O}(i)$ be the other images of the same person in the group, and let $\mathcal{I}$ contain the images with $\mathcal{O}(i)\neq\emptyset$.
The loss is
\begin{equation}
  \mathcal{L}_{\mathrm{id}}=-\frac{1}{|\mathcal{I}|}\sum_{i\in\mathcal{I}}\frac{1}{|\mathcal{O}(i)|}\sum_{a\in\mathcal{O}(i)}
  \log\frac{\exp(\mathbf{e}_i^{\top}\mathbf{e}_a/\tau_{\mathrm{id}})}{\sum_{j\neq i}\exp(\mathbf{e}_i^{\top}\mathbf{e}_j/\tau_{\mathrm{id}})},
  \label{eq:identity}
\end{equation}
with temperature $\tau_{\mathrm{id}}=0.1$, and a group in which no person appears twice does not contribute to $\mathcal{L}_{\mathrm{id}}$.
Since each group pairs the views of the described person with people in similar clothing, \cref{eq:identity} learns the distinction that the pooling relies on, namely that the embeddings of two views of one person lie closer together than those of two similarly dressed people.
The overall training objective is $\mathcal{L}=\mathcal{L}_{\mathrm{match}}+\lambda\,\mathcal{L}_{\mathrm{id}}$ with $\lambda=0.25$.
The identity loss also updates the LoRA weights of the vision encoder, so it shapes the same visual tokens that the language model matches against the description.

\subsection{Identity-Conditioned Pooling}
\label{sec:readout}

Identity-conditioned pooling turns the match scores of the shortlist and the identity embeddings of its images into a ranking that follows the person-level relevance of \cref{eq:relevance}.

\noindent\textbf{From relevance to ranking.}
VLIR first fuses the match score with the similarity $c_i=c(q,v_i)$ of the retriever in \cref{eq:shortlist},
\begin{equation}
  \tilde{s}_i=\zeta(s)_i+\alpha\,\zeta(c)_i,
  \label{eq:fusion}
\end{equation}
where $\zeta$ standardizes the scores of a description over its $K$ candidates and $\alpha\geq0$ weights the retriever.

Under \cref{eq:relevance}, all images of a person share the same relevance.
Assuming that one view that matches the description suffices to identify the person, we score candidate $i$ by the strongest evidence among the views of its person,
\begin{equation}
  \tilde{s}_{\pi(i)}=\max_{j\in\mathcal{C}_q:\,y_j=y_i}\tilde{s}_j,
  \label{eq:person-score}
\end{equation}
where $\pi(i)$ denotes the person that candidate $i$ shows.
Ranking by $\tilde{s}_{\pi(i)}$ orders the people of the shortlist by their best-matching view.
Since identities are unknown at test time, VLIR replaces $\mathbb{I}[y_j=y_i]$ with a soft identity weight
\begin{equation}
  w_{ij}=\sigma\!\left(\frac{\mathbf{e}_i^{\top}\mathbf{e}_j-\theta}{\tau}\right)\ \ (j\neq i),
  \qquad w_{ii}=1,
  \label{eq:weights}
\end{equation}
where $\theta$ is a threshold on the cosine $\mathbf{e}_i^{\top}\mathbf{e}_j$, and $\tau$ is a temperature.
VLIR then pools, for each candidate, the best evidence that identity propagates to it from the shortlist as its pooled score
\begin{equation}
  r_i=\max_{j\in\mathcal{C}_q}\Big[w_{ij}\,\tilde{s}_j+\left(1-w_{ij}\right)\tilde{s}_i\Big].
  \label{eq:readout}
\end{equation}
Each term interpolates between the evidence of candidate $j$, weighted by the belief that $j$ shows the person of candidate $i$, and the candidate's own score.
Each term lies between $\tilde{s}_i$ and $\tilde{s}_j$, so $r_i$ lies between $\tilde{s}_i$ and the fused score of the top candidate $i^\star=\arg\max_j\tilde{s}_j$, and $r_{i^\star}=\tilde{s}_{i^\star}$.
With $w_{ij}=\mathbb{I}[y_j=y_i]$, the pooled score equals the person score of \cref{eq:person-score}.

VLIR ranks the candidates in one of two ways.
\emph{Independent ranking} uses $\tilde{s}$, and \emph{identity-conditioned ranking} uses
\begin{equation}
  \hat{s}_i=\tilde{s}_i+g\,r_i,
  \label{eq:person-mode}
\end{equation}
where $g\geq0$ trades the person-level order against the image-level order, and $g\to\infty$ ranks by the pooled score alone and breaks ties by $\tilde{s}$.
Since no pooled score exceeds that of $i^\star$, $i^\star$ stays first for every $g$, so identity-conditioned ranking keeps the Rank-1 of independent ranking.
The pooling lifts the other views of the described person, which can raise mAP, but when $i^\star$ shows another person, it lifts that person's views as well and can lower R@$k$.
By default, VLIR denotes identity-conditioned ranking.

\subsection{Efficient Inference}
\label{sec:efficient}
The VLM dominates the cost of VLIR since it runs once for every pair of description and candidate.
The identity embedding, in contrast, depends only on the image, so it is computed once per gallery image and reused for every description.
The pooling then adds only one $K\times K$ matrix of cosine similarities per description.
The VLM can thus score only the top $m$ candidates.
The others start from the lowest fused score and rise only when \cref{eq:readout} propagates to them the score of a scored view.

\section{Experiments}
\label{sec:experiments}

\subsection{Datasets and Evaluation Metrics}
\label{sec:datasets}

We evaluate VLIR on CUHK-PEDES~\cite{li2017person}, ICFG-PEDES~\cite{ding2021semantically} and RSTPReid~\cite{zhu2021dssl} with their official splits.
The images of ICFG-PEDES and RSTPReid come from MSMT17~\cite{wei2018person}.
We report R@$k$ ($k=1,5,10$), mAP and mINP~\cite{ye2022deep}.
R@$k$ needs only one relevant image near the top, whereas mAP and mINP reward retrieving every image of the person, which partial correspondence affects most.

\subsection{Experimental Setup}
\label{sec:setup}

VLIR reranks the top $K=100$ images of the released RDE~\cite{qin2024noisy} on every benchmark.
The base VLM is the 8.8B reasoner of Cosmos3-Nano~\cite{nvidia2026cosmos3}, which has the Qwen3-VL architecture~\cite{bai2025qwen3vl}.
Every image is resized to approximately 256 visual tokens.
We apply LoRA~\cite{hu2022lora} with rank 32 and $\alpha_{\mathrm{LoRA}}=64$ to all linear layers of the language model, all 27 vision blocks and the mergers.
Fine-tuning runs for two epochs with AdamW~\cite{loshchilov2019decoupled}, a learning rate of $10^{-4}$, a weight decay of 0.01, a cosine schedule with 5\% warm-up, gradient clipping at 1.0 on the LoRA weights, and 32 groups of $G=20$ candidates per step.
The zero-shot VLM reranker is the base VLM with the same prompt and score.
We report one fine-tuning run per benchmark.
As shown in \cref{tab:seeds} of the supplementary material, over three runs, the standard deviation of R@1 and mAP is at most 0.73 and 0.68 points.

We select all hyperparameters of the fusion and the pooling on validation data and evaluate each test split once.
ICFG-PEDES has no official validation split, so we use the two halves of its training identities from \cref{sec:groups}, each ranked by the RDE and scored by a VLM that were both trained on the other half.
We first select $\theta$ and $\tau$ by the mAP of ranking by the pooled score alone, and then $\alpha$ and $g$ by the mean of R@1, R@5, R@10 and mAP.
This gives $\tau=0.05$ and $\alpha=0.5$ on all three benchmarks, $\theta=0.5$, $0.6$ and $0.5$, and $g=2$, $0.5$ and $0.5$ for CUHK-PEDES, ICFG-PEDES and RSTPReid, which we use unless stated otherwise.
In the supplementary material, \cref{sec:impl} gives further details, and \cref{sec:more-results} gives more experiments.

\subsection{Main Results}
\label{sec:sota}

\begin{table*}[t]
\centering
\caption{Comparison with the state of the art. Published results are as reported in their papers or by CECA. RDE + k-reciprocal and RDE + GCR
are our runs on the released RDE, whose R@1 is 75.84, 67.68 and 65.00, and our rows rerank its top 100. The middle group
lists recent methods with ReID-domain pre-training. Bold and underline mark the best and second best
results in the first and last groups.}
\label{tab:main}
\footnotesize
\tablestyle
\setlength{\tabcolsep}{1.5pt}
\begin{tabularx}{\linewidth}{l|YYYYY|YYYYY|YYYYY}
\toprule
& \multicolumn{5}{c|}{CUHK-PEDES} & \multicolumn{5}{c|}{ICFG-PEDES} & \multicolumn{5}{c}{RSTPReid} \\
\cmidrule{2-6}\cmidrule{7-11}\cmidrule(r){12-16}
Method & R@1 & R@5 & R@10 & mAP & mINP & R@1 & R@5 & R@10 & mAP & mINP & R@1 & R@5 & R@10 & mAP & mINP \\
\midrule
\multicolumn{16}{l}{\textit{Ranking without ReID-domain pre-training}} \\
\cmidrule{1-16}
CFine (TIP'23)~\cite{yan2023clip} & 69.57 & 85.93 & 91.15 & -- & -- & 60.83 & 76.55 & 82.42 & -- & -- & 50.55 & 72.50 & 81.60 & -- & -- \\
IRRA (CVPR'23)~\cite{jiang2023cross} & 73.38 & 89.93 & 93.71 & 66.13 & 50.24 & 63.46 & 80.25 & 85.82 & 38.06 & 7.93 & 60.20 & 81.30 & 88.20 & 47.17 & 25.28 \\
RaSa (IJCAI'23)~\cite{bai2023rasa} & 76.51 & 90.29 & 94.25 & 69.38 & -- & 65.28 & 80.40 & 85.12 & 41.29 & -- & 66.90 & 86.50 & 91.35 & 52.31 & -- \\
TBPS-CLIP (AAAI'24)~\cite{cao2024empirical} & 73.54 & 88.19 & 92.35 & 65.38 & -- & 65.05 & 80.34 & 85.47 & 39.83 & -- & 61.95 & 83.55 & 88.75 & 48.26 & -- \\
CFAM (CVPR'24)~\cite{zuo2024ufinebench} & 75.60 & 90.53 & 94.36 & 67.27 & -- & 65.38 & 81.17 & 86.35 & 39.42 & -- & 62.45 & 83.55 & 91.10 & 49.50 & -- \\
RDE (CVPR'24)~\cite{qin2024noisy}, our retriever & 75.94 & 90.14 & 94.12 & 67.56 & 51.44 & 67.68 & 82.47 & 87.36 & 40.06 & 7.87 & 65.35 & 83.95 & 89.90 & 50.88 & 28.08 \\
CADA-L (TMM'24)~\cite{lin2024cross} & 78.37 & 91.57 & 94.58 & 68.87 & -- & 67.81 & 82.34 & 87.14 & 39.85 & -- & 69.60 & 86.75 & 92.40 & 52.74 & -- \\
MARS (TOMM'25)~\cite{ergasti2025mars} & 77.62 & 90.63 & 94.27 & 71.41 & -- & 67.60 & 81.47 & 85.79 & 44.93 & -- & 67.55 & 86.65 & 91.35 & 52.92 & -- \\
ICL + THI (CVPR'25)~\cite{qin2025human} & 77.91 & 90.27 & 94.14 & 69.13 & 53.40 & 69.02 & 82.45 & 87.36 & 41.21 & 8.30 & 70.55 & 85.95 & 91.65 & 53.68 & 30.13 \\
TBPS-CLIP + CalibCLIP (MM'25)~\cite{cao2024empirical,kang2025calibclip} & 76.72 & 91.80 & 95.47 & 67.58 & -- & 66.78 & 83.40 & 87.73 & 41.81 & -- & 62.82 & 85.02 & 89.71 & 50.51 & -- \\
3RTPR (TIP'25)~\cite{nguyen2025enhancing} & 77.00 & 91.00 & 94.80 & 68.60 & -- & 67.80 & 82.70 & 87.50 & 40.80 & -- & 66.30 & 85.00 & 90.30 & 52.10 & -- \\
GAHR (TIFS'25)~\cite{qi2025granularity} & 76.64 & 90.46 & 94.10 & 66.81 & -- & 68.69 & 82.83 & 87.40 & 42.10 & -- & 68.85 & 86.50 & 91.10 & 53.60 & -- \\
QC-Align + CADA (CVPR'26)~\cite{li2026quota,lin2024cross} & 79.31 & 91.86 & 95.17 & -- & -- & 68.79 & 83.16 & 87.81 & -- & -- & 71.10 & 87.50 & 92.75 & -- & -- \\
CECA (CVPR'26)~\cite{zou2026tackling} & 78.30 & 91.10 & 94.09 & 65.92 & -- & 72.25 & 85.31 & 89.32 & 37.57 & -- & 71.40 & 88.30 & 93.35 & 52.07 & -- \\
CMAM (TPAMI'26)~\cite{zuo2026achieving} & 77.12 & 92.03 & 94.84 & 69.88 & -- & 68.13 & 82.96 & 87.67 & 41.92 & -- & -- & -- & -- & -- & -- \\
\midrule
\oursgreen \textbf{VLIR, VLM reranker alone (ours)} & \underline{81.68} & \underline{92.85} & \underline{95.84} & \underline{74.58} & \underline{61.04} & \underline{73.45} & \underline{85.39} & \underline{89.57} & \underline{47.83} & \underline{10.38} & \underline{75.75} & \underline{89.45} & \underline{93.70} & \underline{61.87} & \underline{38.02} \\
\oursgreen \textbf{VLIR, independent ranking (ours)} & \textbf{83.77} & \textbf{93.71} & \textbf{96.36} & \textbf{76.01} & \textbf{62.59} & \textbf{75.56} & \textbf{86.41} & \textbf{89.87} & \textbf{48.11} & \textbf{10.49} & \textbf{77.55} & \textbf{90.00} & \textbf{94.35} & \textbf{63.19} & \textbf{39.34} \\
\midrule
\multicolumn{16}{l}{\textit{Ranking with ReID-domain pre-training (for reference)}} \\
\cmidrule{1-16}
HAM + RDE (CVPR'25)~\cite{jiang2025modeling,qin2024noisy} & 77.99 & 91.34 & 95.03 & 69.72 & -- & 69.95 & 83.88 & 88.39 & 42.72 & -- & 72.50 & 87.70 & 91.95 & 55.47 & -- \\
ICL + THI, NAM init. (CVPR'25)~\cite{qin2025human,tan2024harnessing} & 79.06 & 91.26 & 94.72 & 70.44 & 54.70 & 70.05 & 83.35 & 87.91 & 42.70 & 9.13 & 72.55 & 86.60 & 91.30 & 55.19 & 31.72 \\
CECA, HAM init. (CVPR'26)~\cite{zou2026tackling,jiang2025modeling} & 79.65 & 92.35 & 95.27 & 67.07 & -- & 74.32 & 86.33 & 90.00 & 39.56 & -- & 73.45 & 89.80 & 93.45 & 55.44 & -- \\
\midrule
\multicolumn{16}{l}{\textit{Re-ranking with relations among candidates, without ReID-domain pre-training}} \\
\cmidrule{1-16}
RDE + k-reciprocal~\cite{qin2024noisy,zhong2017re} & \underline{75.78} & 83.84 & \underline{92.59} & 74.71 & 67.57 & \underline{66.61} & \underline{77.08} & \underline{80.88} & 47.75 & 11.53 & \underline{64.40} & \underline{75.30} & \underline{84.90} & 58.59 & 41.43 \\
RDE + GCR~\cite{qin2024noisy,zhang2022graph} & 74.42 & \underline{85.88} & 91.54 & \underline{75.09} & \underline{69.21} & 64.78 & 73.99 & 78.56 & \underline{48.25} & \textbf{11.89} & 63.00 & 74.85 & 83.50 & \underline{60.71} & \underline{46.09} \\
\midrule
\oursgreen \textbf{VLIR, identity-conditioned ranking (ours)} & \textbf{83.77} & \textbf{91.99} & \textbf{95.44} & \textbf{82.46} & \textbf{75.65} & \textbf{75.56} & \textbf{85.39} & \textbf{88.96} & \textbf{51.66} & \underline{11.86} & \textbf{77.55} & \textbf{88.65} & \textbf{93.35} & \textbf{67.95} & \textbf{47.57} \\
\bottomrule
\end{tabularx}
\end{table*}

\begin{table*}[t]
\centering
\caption{Cross-dataset results. Ours use the source's RDE and hyperparameters. The ablation $\alpha=0$ removes the
fusion and $\alpha=g=0$ keeps only the VLM reranker. Others as reported by ICL~\cite{qin2025human},
CECA~\cite{zou2026tackling} and QC-Align~\cite{li2026quota}. \Cref{tab:cross-full} gives R@5, R@10 and more methods.}
\label{tab:cross}
\footnotesize
\tablestyle
\setlength{\tabcolsep}{2.0pt}
\begin{tabularx}{\linewidth}{l|YY|YY|YY|YY|YY|YY}
\toprule
& \multicolumn{2}{c|}{CUHK$\,\rightarrow\,$ICFG} & \multicolumn{2}{c|}{CUHK$\,\rightarrow\,$RSTP} & \multicolumn{2}{c|}{ICFG$\,\rightarrow\,$CUHK} & \multicolumn{2}{c|}{ICFG$\,\rightarrow\,$RSTP} & \multicolumn{2}{c|}{RSTP$\,\rightarrow\,$CUHK} & \multicolumn{2}{c}{RSTP$\,\rightarrow\,$ICFG} \\
\cmidrule{2-3}\cmidrule{4-5}\cmidrule{6-7}\cmidrule{8-9}\cmidrule{10-11}\cmidrule(r){12-13}
Method & R@1 & mAP & R@1 & mAP & R@1 & mAP & R@1 & mAP & R@1 & mAP & R@1 & mAP \\
\midrule
RDE (CVPR'24)~\cite{qin2024noisy} & 48.18 & 25.00 & 54.90 & 41.27 & 38.11 & 34.16 & 49.25 & 38.46 & 36.94 & 33.65 & 42.17 & 26.37 \\
ICL + THI (CVPR'25)~\cite{qin2025human} & 52.80 & 25.60 & 61.30 & 43.42 & 49.29 & 40.82 & 60.15 & 43.72 & 47.35 & 38.91 & 50.52 & \underline{29.26} \\
QC-Align + CADA (CVPR'26)~\cite{li2026quota,lin2024cross} & 53.68 & -- & -- & -- & 55.55 & -- & -- & -- & -- & -- & -- & -- \\
CECA (CVPR'26)~\cite{zou2026tackling} & 47.76 & 14.77 & \underline{63.10} & 37.66 & 44.54 & 33.05 & 61.10 & 40.42 & 41.63 & 26.74 & 43.65 & 29.18 \\
Zero-shot VLM reranker & \underline{53.85} & \underline{27.74} & 61.40 & \underline{44.75} & \underline{64.46} & \underline{53.38} & \underline{61.55} & \underline{45.00} & \underline{64.15} & \underline{53.03} & \underline{53.59} & 29.20 \\
\midrule
\oursgreen \textbf{VLIR (ours)} & \textbf{64.25} & \textbf{37.09} & \textbf{72.75} & \textbf{59.14} & \textbf{69.67} & \textbf{60.70} & \textbf{68.45} & \textbf{58.65} & \textbf{66.24} & \textbf{58.27} & \textbf{61.20} & \textbf{38.81} \\
\midrule
\oursgreen \textbf{VLIR, $\alpha=0$ (ours)} & 64.91 & 37.45 & 73.30 & 59.98 & 71.67 & 62.16 & 69.05 & 59.07 & 67.74 & 59.17 & 62.09 & 38.94 \\
\oursgreen \textbf{VLIR, $\alpha=g=0$ (ours)} & 64.91 & 35.27 & 73.30 & 56.32 & 71.67 & 60.56 & 69.05 & 55.12 & 67.74 & 57.78 & 62.09 & 36.79 \\
\bottomrule
\end{tabularx}
\end{table*}

\Cref{tab:main} compares three rankings of VLIR with recent methods, the \textbf{VLM reranker alone} by the match score $s$, \textbf{independent ranking} by the fused score $\tilde{s}$ of \cref{eq:fusion}, and \textbf{identity-conditioned ranking} by $\hat{s}$ of \cref{eq:person-mode}.
Identity-conditioned ranking uses relations among the candidates, so a third group compares it with the released RDE re-ranked by k-reciprocal re-ranking~\cite{zhong2017re} and by GCR~\cite{zhang2022graph}, both tuned on the same validation data.

The VLM reranker alone outperforms all published methods without ReID-domain pre-training, by 1.20--4.35 points of R@1 and 2.90--8.19 points of mAP.
Fusion with the retriever adds 1.80--2.12 points of R@1, likely because the retriever's global embeddings complement the VLM's fine-grained matching.
Independent ranking also outperforms the methods with ReID-domain pre-training in R@1 and mAP, although VLIR is fine-tuned only on the training split of each benchmark.
Identity-conditioned ranking keeps the Rank-1 of independent ranking by construction, whereas \mbox{k-reciprocal} re-ranking and GCR lower the R@1 of the released RDE by up to 1.07 and 2.90 points.
It raises mAP by 3.55--6.45 points but gives up 1.01--1.72 points of R@5, because when the top candidate shows another person, the pooling also lifts that person's other views.

\subsection{Generalization Across Datasets and VLMs}
\label{sec:generalization}

\noindent\textbf{Cross-dataset evaluation.}
Following ICL and CECA, we train on one benchmark and test on the other two.
\Cref{tab:cross} shows that the VLM reranker alone outperforms the best published result in every setting, by 7.95--20.39 points of R@1 and 7.53--19.74 points of mAP.
As shown in \cref{tab:cross-full} of the supplementary material, it also leads in R@5 and R@10.
Part of this robustness comes from the general pre-training of the VLM, since the zero-shot VLM reranker already exceeds the best published R@1 in five of the six settings, and fine-tuning on the source adds 3.59--11.90 points.
Unlike in the within-dataset setting, removing the fusion ($\alpha=0$) raises both R@1 and mAP across datasets.
The fusion weight is selected on the source, and the balance between the two scores that suits the source does not carry over to the other two benchmarks.
The pooling alone keeps the R@1 of the VLM reranker and raises mAP in every setting, so the identity embeddings transfer across datasets.

\noindent\textbf{Another VLM.}
ICL and CECA use the older Qwen2-VL-7B~\cite{wang2024qwen2vl}.
We fine-tune it with the same recipe and select its hyperparameters in the same way.
\Cref{tab:backbone} shows that independent ranking outperforms ICL with THI on all eight metrics and CECA on seven, by 3.38--4.00 points of R@1 and 5.29--6.69 points of mAP over the better of the two.
Identity-conditioned ranking again adds \mbox{4.90--5.42} points of mAP.
Thus, both gains hold across VLMs.

\begin{table}[t]
\centering
\caption{Our recipe on Qwen2-VL-7B, the VLM of ICL and CECA. Independent and Identity-cond.\ are VLIR's two
rankings.}
\label{tab:backbone}
\footnotesize
\tablestyle
\setlength{\tabcolsep}{0.9pt}
\begin{tabularx}{\linewidth}{l|YYYY|YYYY}
\toprule
& \multicolumn{4}{c|}{CUHK-PEDES} & \multicolumn{4}{c}{RSTPReid} \\
\cmidrule{2-5}\cmidrule(r){6-9}
Method & R@1 & R@5 & R@10 & mAP & R@1 & R@5 & R@10 & mAP \\
\midrule
ICL + THI~\cite{qin2025human} & 77.91 & 90.27 & 94.14 & 69.13 & 70.55 & 85.95 & 91.65 & 53.68 \\
CECA~\cite{zou2026tackling} & 78.30 & 91.10 & 94.09 & 65.92 & 71.40 & 88.30 & \textbf{93.35} & 52.07 \\
\midrule
\multicolumn{9}{l}{\textit{Our recipe on Qwen2-VL-7B}} \\
\cmidrule{1-9}
\oursgreen \textbf{VLM reranker} & \underline{78.75} & 91.98 & \underline{95.42} & 71.93 & \underline{71.75} & \underline{88.95} & 93.05 & 58.32 \\
\oursgreen \textbf{Independent} & \textbf{81.68} & \textbf{92.87} & \textbf{96.07} & \underline{74.42} & \textbf{75.40} & \textbf{89.10} & \underline{93.20} & \underline{60.37} \\
\oursgreen \textbf{Identity-cond.} & \textbf{81.68} & \underline{92.07} & 95.29 & \textbf{79.85} & \textbf{75.40} & 88.45 & 92.50 & \textbf{65.28} \\
\bottomrule
\end{tabularx}
\end{table}

\subsection{Efficient Inference}
\label{sec:efficiency}

\begin{figure}[t]
  \centering
  \includegraphics[width=\linewidth]{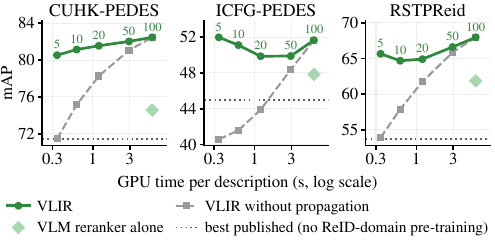}
  \caption{mAP and GPU time when the VLM scores the top $m$ candidates, with $m$ at each point.
  Without propagation, the rest keep the retriever order. GPU time is measured on CUHK-PEDES.}
  \label{fig:efficiency}
\end{figure}

Scoring the top 100 takes 5.86\,s per description on one A100, whereas the identity embedding of a gallery image takes 18\,ms, once and offline, and the pooling takes 0.28\,ms per description on the CPU.
\Cref{fig:efficiency} shows that the efficient variant, in which the VLM scores only the top $m$ candidates, keeps most of the mAP of VLIR.
With the top 10, it needs 9.5 times less GPU time than the VLM reranker alone on all 100 candidates and still outperforms it by 2.81--6.56 points of mAP.
Without propagation, the mAP of the top-10 variant decreases by 5.98--9.52 points, and the gap grows as $m$ shrinks.
As shown in \cref{tab:efficiency} of the supplementary material, the top-5 variant takes 0.34\,s per description, close to the 0.25--0.31\,s that ICL with THI reports, and exceeds it by 4.24--4.56 points of R@1 and 10.76--11.97 points of mAP.

\subsection{Transferability of the Identity Head}
\label{sec:readout-analysis}

\begin{table}[t]
\centering
\caption{Pointwise mAP of five matching models on the RDE top 100, and the gains of the best-view oracle (+O) and
the pooling (+P). The oracle uses the test labels, and the pooling ranks by the pooled score alone with the VLM
identity head.}
\label{tab:transfer}
\footnotesize
\tablestyle
\setlength{\tabcolsep}{0.8pt}
\begin{tabularx}{\linewidth}{l|YYY|YYY|YYY}
\toprule
& \multicolumn{3}{c|}{CUHK-PEDES} & \multicolumn{3}{c|}{ICFG-PEDES} & \multicolumn{3}{c}{RSTPReid} \\
\cmidrule{2-4}\cmidrule{5-7}\cmidrule(r){8-10}
Model & mAP & +O & +P & mAP & +O & +P & mAP & +O & +P \\
\midrule
RDE~\cite{qin2024noisy} & 67.52 & +14.7 & +10.1 & 40.04 & +17.5 & +11.2 & 50.85 & +21.8 & +12.7 \\
APTM~\cite{yang2023towards} & 66.17 & +16.1 & +11.8 & 40.99 & +16.7 & +10.8 & 51.83 & +21.7 & +13.1 \\
RaSa~\cite{bai2023rasa} & 69.63 & +13.0 & +8.8 & 42.45 & +14.7 & +8.5 & 52.77 & +21.0 & +12.0 \\
Zero-shot VLM & 57.16 & +17.6 & +12.7 & 34.56 & +20.1 & +12.5 & 45.72 & +25.1 & +15.6 \\
Fine-tuned VLM & 74.58 & +11.0 & +7.6 & 47.83 & +10.7 & +5.9 & 61.87 & +16.1 & +9.0 \\
\bottomrule
\end{tabularx}
\end{table}

\noindent\textbf{Transfer to other matching models.}
\Cref{tab:transfer} scores the same shortlists with the released RDE, APTM~\cite{yang2023towards}, RaSa~\cite{bai2023rasa} and the zero-shot and fine-tuned VLM rerankers.
The best-view oracle (+O), which gives every view of the described person the score of its best-matching view, raises the mAP of every model.
With the identity embeddings and the $\theta$ and $\tau$ of the VLM reranker, the pooling (+P) recovers 55.2--73.4\% of this gain.
As shown in \cref{tab:retriever-head} of the supplementary material, an identity head trained on frozen retriever features also improves the retriever's own ranking.
Together, these results indicate that identity association can serve as a generic component for retrievers and rerankers.

\noindent\textbf{Transfer to k-reciprocal re-ranking.}
To test whether the identity head transfers to another re-ranking rule, we apply it to k-reciprocal re-ranking~\cite{zhong2017re}.
As shown in \cref{tab:rerank} of the supplementary material, replacing the RDE features with the identity head raises the mAP of \mbox{k-reciprocal} re-ranking on $\tilde{s}$ by \mbox{1.39--2.72} points, above every rule with the RDE features, GCR~\cite{zhang2022graph} included.
When the VLM scores only the top 10, this gain grows to \mbox{1.84--3.72} points.
The pooling matches the mAP of \mbox{k-reciprocal} re-ranking in both settings, gives a Rank-1 guarantee and runs 37 times faster.

\subsection{Ablation Study}
\label{sec:ablation}

\begin{table}[t]
\centering
\caption{Ablation of the fine-tuning recipe on the match score.}
\label{tab:ablation}
\footnotesize
\tablestyle
\setlength{\tabcolsep}{2pt}
\begin{tabularx}{\linewidth}{l|YY|YY}
\toprule
& \multicolumn{2}{c|}{CUHK-PEDES} & \multicolumn{2}{c}{RSTPReid} \\
\cmidrule{2-3}\cmidrule(r){4-5}
Model & R@1 & mAP & R@1 & mAP \\
\midrule
Zero-shot & 65.30 & 57.16 & 61.15 & 45.72 \\
\midrule
\ours \textbf{Final recipe} & 81.68 & 74.58 & 75.75 & 61.87 \\
w/o $\mathcal{L}_{\mathrm{rank}}$ & 80.34\worse{1.34} & 75.40\better{0.82} & 73.45\worse{2.30} & 62.56\better{0.69} \\
w/o $\mathcal{L}_{\mathrm{point}}$ & 82.03\better{0.35} & 73.02\worse{1.56} & 75.80\better{0.05} & 58.79\worse{3.08} \\
w/o $\mathcal{L}_{\mathrm{id}}$ & 81.47\worse{0.21} & 74.20\worse{0.38} & 74.50\worse{1.25} & 60.83\worse{1.04} \\
LoRA on 3 vision blocks & 79.91\worse{1.77} & 72.26\worse{2.32} & 72.45\worse{3.30} & 58.37\worse{3.50} \\
Positives from top 100 & 80.52\worse{1.16} & 73.55\worse{1.03} & 68.10\worse{7.65} & 55.75\worse{6.12} \\
\bottomrule
\end{tabularx}
\end{table}

\noindent\textbf{Fine-tuning recipe.}
\Cref{tab:ablation} ablates the fine-tuning recipe on the match score.
The final recipe raises the R@1 and mAP of the zero-shot VLM reranker by 14.60--17.42 points.
Without the listwise term, R@1 decreases, and without the pointwise term, mAP decreases, consistent with \cref{sec:reranker}, where the listwise term focuses on the top and the pointwise term trains every view.
Removing the identity loss changes the match score little.
LoRA on only the last 3 vision blocks lowers both metrics on both benchmarks.
To test whether training on lower-ranked views of the person improves matching, the variant with positives from the top 100 adds to each group the views of the described person that the retriever ranks below the top 20, in place of its lowest-ranked negatives.
Both metrics then decrease.
VLIR instead reaches such views through identity association.
As shown in \cref{tab:ablation-full} of the supplementary material, the fusion and the pooling keep every other change within 2.62 points of R@1 and mAP in VLIR.
Removing the identity loss, in contrast, lowers the mAP of VLIR by 4.33 and 5.17 points.

\begin{table}[t]
\centering
\caption{Identity sources for ranking the final model's scores by the pooled score alone. $\bar{\mathbf{z}}$: the mean
visual token, the input of the identity head. $\mathbf{e}$: the output of the identity head.}
\label{tab:identity}
\footnotesize
\tablestyle
\setlength{\tabcolsep}{3pt}
\begin{tabularx}{\linewidth}{ll|YY|YY}
\toprule
& & \multicolumn{2}{c|}{CUHK-PEDES} & \multicolumn{2}{c}{RSTPReid} \\
\cmidrule{3-4}\cmidrule(r){5-6}
Model & Embedding & mAP & mINP & mAP & mINP \\
\midrule
\multicolumn{2}{l|}{No pooling} & 74.58 & 61.04 & 61.87 & 38.02 \\
\midrule
RDE & features & 80.72 & 73.30 & 68.26 & 47.75 \\
\midrule
w/o $\mathcal{L}_{\mathrm{id}}$ & $\bar{\mathbf{z}}$ & 77.71 & 66.62 & 62.97 & 38.70 \\
Final recipe & $\bar{\mathbf{z}}$ (pre id.\ head) & 80.41 & 72.54 & 68.02 & 45.92 \\
\ours \textbf{Final recipe} & \textbf{$\mathbf{e}$ (post id.\ head)} & 82.20 & 77.08 & 70.84 & 52.67 \\
\bottomrule
\end{tabularx}
\end{table}

\noindent\textbf{Identity loss and identity head.}
\Cref{tab:identity} compares the embeddings that the pooling uses as identity.
Without the identity loss, the mean visual token gives the pooling a lower mAP than the image features of RDE.
With it, the output of the identity head gives a higher mAP than these features.
Representation learning commonly discards a projection head after training~\cite{chen2020simple,khosla2020supervised}, since the features before it often transfer better~\cite{bordes2023guillotine,xue2024investigating}.
We thus also test the input of the identity head and find that it serves the pooling worse than the output, since the pooling needs the identity on which the head is trained.
Overall, the identity loss makes the identity embeddings better than RDE's features.

\noindent\textbf{Hyperparameters of the pooling.}
As shown in \cref{fig:parameters} of the supplementary material, the validation mAP stays within 0.95--1.24 points of the best on all three benchmarks over $\theta\in[0.4,0.6]$ and every tested $\tau$, so the pooling is robust to $\theta$ and $\tau$.
A larger $g$ raises mAP but lowers R@5, and the selected $g$ keeps 55--86\% of the mAP gain of $g\to\infty$ at 15--46\% of its R@5 loss.

\subsection{Qualitative Results}
\label{sec:visualization}

\begin{figure}[t]
  \centering
  \includegraphics[width=\linewidth]{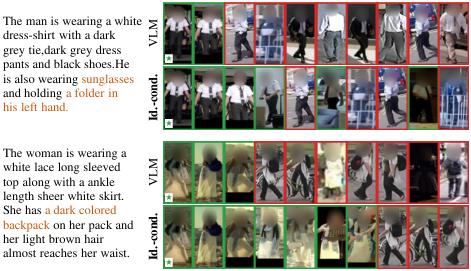}
  \caption{Top 10 of the VLM reranker alone (upper row) and of identity-conditioned ranking (lower row) on CUHK-PEDES.
  Green frames mark the described person, red frames other people, and a star the source view. Orange text marks the described attributes that the other views hide.}
  \label{fig:gallery}
\end{figure}

\Cref{fig:gallery} compares the top 10 of the VLM reranker alone and of identity-conditioned ranking for two descriptions from CUHK-PEDES.
In the first example, three views of the man show neither the sunglasses nor the folder, and the VLM reranker alone ranks them 24th, 38th and 50th, below other men in white shirts and ties.
In the second example, four views of the woman hide the described backpack, and the VLM reranker alone ranks them 33rd to 51st.
Identity-conditioned ranking places all shortlisted views of both people in its top 10.
These examples show that identity recovers the views that correspond only partially to the description.
As shown in \cref{tab:source-removed} of the supplementary material, identity-conditioned ranking still raises the mAP of independent ranking by 3.31--3.85 points when the source image of each description is removed from the gallery.

\section{Conclusion}
\label{sec:conclusion}

We introduced VLIR, a single VLM that scores the relevance of each candidate to a description and learns a query-independent identity embedding.
Identity-conditioned pooling propagates the evidence of the best-matching view to the other views of the same person while preserving the top-ranked candidate.
Experiments on three benchmarks show that VLIR outperforms existing methods in R@1 and mAP, including those with ReID-domain pre-training, and also leads in both metrics across datasets.
The identity head transfers to other matching models, and the efficient variant, in which the VLM scores only the top candidates, retains most of the mAP with far less GPU time.

\noindent\textbf{Limitations and future work.}
VLIR reranks only the shortlist of a retriever, so its gain is bounded by the views that the retriever finds.
An identity head trained on the frozen features of the retriever also improves the retriever's own ranking.
This motivates integrating identity association into first-stage retrieval.
More broadly, we see the generic idea of learning identity alongside relevance as a promising direction for future work.

\section*{LLM Usage Statement}
We used LLM-based coding assistants, Anthropic Claude Code and OpenAI Codex, in this work.
The authors conceived the research question, designed the method and the experiments, and used the assistants to improve and refine them.
The assistants helped find and summarize related papers and supported method implementation, experiment execution and result analysis.
The assistants also drafted parts of the manuscript under the authors' direction and in iterative discussion with them, helped with editing, grammar, checking references, LaTeX formatting and drawing the figures, and gave feedback on drafts.
The VLMs fine-tuned and evaluated in this paper are the object of study, and no LLM was used to create or annotate data.
The authors reviewed and verified AI-assisted work and take full responsibility for this paper.

{
    \small
    \bibliographystyle{ieeenat_fullname}
    \bibliography{main}
}

\clearpage
\maketitlesupplementary
\appendix

\section{Concurrent Work}
\label{sec:concurrent}
RIVA~\cite{wang2026riva} is a concurrent reranker for TIPR that, like VLIR, uses a VLM and relations among retrieved candidates. It trains the VLM on identity-level image association and clusters the top candidates to calibrate their scores.
The main difference is how identity enters the ranking.
VLIR learns a query-independent identity embedding for every gallery image, computed once offline, and uses it to propagate the score of the best-matching view to the views of the same person while keeping the top-ranked candidate in place by construction, whereas RIVA groups the candidates by clustering and uses the image association as context for the VLM.

\section{Implementation Details}
\label{sec:impl}

\noindent\textbf{Prompt.}
The VLM receives the image followed by the text below, where \texttt{\{query\}} is the description, and the answer tags follow RankVideo~\cite{skow2026rankvideo}.
The assistant turn is prefilled with \texttt{<answer>}, and the match score $s$ is read at the next token.
\begin{quote}\small\ttfamily
Query: "\{query\}"\\
Does the person in the image fully match the query? Answer with <answer>yes</answer> or <answer>no</answer>.
\end{quote}

\noindent\textbf{Image resolution.}
For Cosmos3-Nano~\cite{nvidia2026cosmos3}, each image is resized with \texttt{fetch\_image} of the \texttt{qwen-vl-utils} package to an area of 240--256 visual tokens of $32\times32$ pixels.
Rounding each side to whole tokens gives 222--280 tokens per image, with a median of 256--260.

\noindent\textbf{Published results.}
\Cref{tab:main} takes the results of 3RTPR~\cite{nguyen2025enhancing} and GAHR~\cite{qi2025granularity} from Table 1 of CECA~\cite{zou2026tackling} and the other published results from their own papers.
The results of 3RTPR are those of its ensemble model, whose R@10 on ICFG-PEDES is 87.50 in CECA and 87.6 in its own paper.
For CFAM~\cite{zuo2024ufinebench}, we use the ViT-L/14 results reported in version 6 of its arXiv paper, which ICL~\cite{qin2025human} also compares with.
For CMAM~\cite{zuo2026achieving}, we use its best model, which is trained with additional descriptions generated by LLMs and VLMs.
MARS~\cite{ergasti2025mars} also reports MARS++, which is pre-trained on MALS~\cite{yang2023towards}.
Every VLIR row of \cref{tab:main}, including the VLM reranker alone, exceeds every result reported for MARS++.

\noindent\textbf{First-stage retriever.}
In our evaluation, the released RDE~\cite{qin2024noisy} checkpoints reach 75.84, 67.68 and 65.00 R@1 on CUHK-PEDES, ICFG-PEDES and RSTPReid, close to their published results in \cref{tab:main}.

\noindent\textbf{Training groups.}
The two cross-fit RDEs of each benchmark are trained with RDE's released code and hyperparameters.
Each half of the training identities of CUHK-PEDES and RSTPReid is divided at random into sub-galleries of 1,000 and 200 identities, the sizes of their validation splits, with all images of an identity in one sub-gallery and the leftover identities forming one smaller sub-gallery.
Each half of ICFG-PEDES contains 1,551 identities and forms one gallery.
The final models are trained on 65,212, 31,512 and 33,330 groups for CUHK-PEDES, ICFG-PEDES and RSTPReid, and only 6, 19 and 6 of these groups contain no person twice.

\noindent\textbf{Search grids.}
The pooling uses $\theta\in\{0.3,0.4,0.5,0.6,0.7\}$ and $\tau\in\{0.02,0.05,0.1\}$ for the identity heads of the VLMs, selected by the mAP of ranking by the pooled score alone.
For every other identity source, namely the features of RDE, the head on them in \cref{tab:retriever-head}, the mean tokens and the separately trained head in \cref{sec:more-results}, and for the VLM head in \cref{tab:rerank}, $\theta$ also takes the values 0.8, 0.9, 0.95 and 0.99, which the mean tokens need because their cosines concentrate near 1.
In \cref{tab:rerank}, every rule, the pooling included, is tuned by mAP for each setting on the same 512 sampled descriptions of the validation split or of each fold.
Sampling keeps the grid searches of k-reciprocal re-ranking~\cite{zhong2017re} and GCR~\cite{zhang2022graph} tractable.
The fusion weight $\alpha\in\{0,0.25,0.5,0.75,1,1.5,2\}$ and the pooling weight $g\in\{0.125,0.25,0.5,1,2,4,\infty\}$ are selected by the mean of R@1, R@5, R@10 and mAP.

\section{Additional Results}
\label{sec:more-results}

\begin{table*}[t]
\centering
\caption{Cross-dataset results of \cref{tab:cross} with R@5, R@10, more methods and the in-domain columns of
\cref{tab:main}. Bold and underline mark the best and second best in each block,
without the ablations $\alpha=0$, which removes the fusion, and $\alpha=g=0$, which keeps only the VLM reranker. The published
cross-dataset results are those reported by ICL~\cite{qin2025human},
CECA~\cite{zou2026tackling} and QC-Align~\cite{li2026quota}.}
\label{tab:cross-full}
\footnotesize
\tablestyle
\setlength{\tabcolsep}{2.2pt}
\begin{tabularx}{\linewidth}{l|YYYY|YYYY|YYYY}
\toprule
& \multicolumn{4}{c|}{CUHK-PEDES} & \multicolumn{4}{c|}{ICFG-PEDES} & \multicolumn{4}{c}{RSTPReid} \\
\cmidrule{2-5}\cmidrule{6-9}\cmidrule(r){10-13}
Method & R@1 & R@5 & R@10 & mAP & R@1 & R@5 & R@10 & mAP & R@1 & R@5 & R@10 & mAP \\
\midrule
\multicolumn{13}{l}{\textit{Trained on CUHK-PEDES}} \\
IRRA (CVPR'23)~\cite{jiang2023cross} & 73.38 & 89.93 & 93.71 & 66.13 & 42.41 & 62.11 & 69.62 & 21.77 & 53.25 & 77.15 & 85.35 & 39.63 \\
TBPS-CLIP (AAAI'24)~\cite{cao2024empirical} & 73.54 & 88.19 & 92.35 & 65.38 & 45.53 & 63.81 & 71.35 & 23.73 & 53.05 & 76.15 & 83.65 & 38.18 \\
RDE (CVPR'24)~\cite{qin2024noisy} & 75.94 & 90.14 & 94.12 & 67.56 & 48.18 & 66.30 & 73.70 & 25.00 & 54.90 & 77.50 & 86.50 & 41.27 \\
ICL (CVPR'25)~\cite{qin2025human} & 76.41 & 90.48 & 94.33 & 68.04 & 48.57 & 66.66 & 73.75 & 25.30 & 55.80 & 79.60 & 87.65 & 42.09 \\
ICL + THI (CVPR'25)~\cite{qin2025human} & 77.91 & 90.27 & 94.14 & \underline{69.13} & 52.80 & 66.49 & 73.49 & 25.60 & 61.30 & 79.25 & 87.40 & 43.42 \\
QC-Align + CADA (CVPR'26)~\cite{li2026quota,lin2024cross} & \underline{79.31} & \underline{91.86} & \underline{95.17} & -- & 53.68 & 68.72 & 76.22 & -- & -- & -- & -- & -- \\
CECA (CVPR'26)~\cite{zou2026tackling} & 78.30 & 91.10 & 94.09 & 65.92 & 47.76 & 65.89 & 73.22 & 14.77 & \underline{63.10} & 81.00 & 87.60 & 37.66 \\
Zero-shot VLM reranker & 65.30 & 82.98 & 89.57 & 57.16 & \underline{53.85} & \underline{72.23} & \underline{78.60} & \underline{27.74} & 61.40 & \underline{83.05} & \underline{89.75} & \underline{44.75} \\
\midrule
\oursgreen \textbf{VLIR (ours)} & \textbf{83.77} & \textbf{91.99} & \textbf{95.44} & \textbf{82.46} & \textbf{64.25} & \textbf{75.21} & \textbf{79.78} & \textbf{37.09} & \textbf{72.75} & \textbf{85.65} & \textbf{90.90} & \textbf{59.14} \\
\midrule
\oursgreen \textbf{VLIR, $\alpha=0$ (ours)} & 81.68 & 91.34 & 94.80 & 81.14 & 64.91 & 76.01 & 80.74 & 37.45 & 73.30 & 87.10 & 91.40 & 59.98 \\
\oursgreen \textbf{VLIR, $\alpha=g=0$ (ours)} & 81.68 & 92.85 & 95.84 & 74.58 & 64.91 & 78.00 & 82.85 & 35.27 & 73.30 & 88.40 & 93.65 & 56.32 \\
\midrule
\multicolumn{13}{l}{\textit{Trained on ICFG-PEDES}} \\
IRRA (CVPR'23)~\cite{jiang2023cross} & 33.48 & 56.29 & 66.33 & 31.56 & 63.46 & 80.25 & 85.82 & 38.06 & 45.30 & 69.25 & 78.80 & 36.82 \\
TBPS-CLIP (AAAI'24)~\cite{cao2024empirical} & 37.85 & 58.53 & 67.74 & 33.60 & 65.05 & 80.34 & 85.47 & 39.83 & 48.35 & 71.85 & 80.20 & 38.63 \\
RDE (CVPR'24)~\cite{qin2024noisy} & 38.11 & 59.24 & 68.44 & 34.16 & 67.68 & 82.47 & 87.36 & 40.06 & 49.25 & 72.10 & 80.20 & 38.46 \\
ICL (CVPR'25)~\cite{qin2025human} & 42.87 & 64.20 & 73.44 & 38.19 & 68.11 & 82.59 & 87.52 & 40.81 & 52.50 & 75.05 & 83.00 & 41.82 \\
ICL + THI (CVPR'25)~\cite{qin2025human} & 49.29 & 64.34 & 73.55 & 40.82 & 69.02 & 82.45 & 87.36 & \underline{41.21} & 60.15 & 75.30 & 83.15 & 43.72 \\
QC-Align + CADA (CVPR'26)~\cite{li2026quota,lin2024cross} & 55.55 & 72.01 & 77.49 & -- & 68.79 & 83.16 & 87.81 & -- & -- & -- & -- & -- \\
CECA (CVPR'26)~\cite{zou2026tackling} & 44.54 & 65.04 & 73.26 & 33.05 & \underline{72.25} & \underline{85.31} & \textbf{89.32} & 37.57 & 61.10 & 79.70 & \underline{89.95} & 40.42 \\
Zero-shot VLM reranker & \underline{64.46} & \underline{80.91} & \underline{86.00} & \underline{53.38} & 57.40 & 76.92 & 83.71 & 34.56 & \underline{61.55} & \underline{83.30} & \textbf{90.50} & \underline{45.00} \\
\midrule
\oursgreen \textbf{VLIR (ours)} & \textbf{69.67} & \textbf{82.68} & \textbf{86.89} & \textbf{60.70} & \textbf{75.56} & \textbf{85.39} & \underline{88.96} & \textbf{51.66} & \textbf{68.45} & \textbf{84.55} & 88.85 & \textbf{58.65} \\
\midrule
\oursgreen \textbf{VLIR, $\alpha=0$ (ours)} & 71.67 & 84.31 & 87.91 & 62.16 & 73.45 & 84.32 & 88.48 & 51.10 & 69.05 & 83.85 & 89.55 & 59.07 \\
\oursgreen \textbf{VLIR, $\alpha=g=0$ (ours)} & 71.67 & 84.60 & 88.00 & 60.56 & 73.45 & 85.39 & 89.57 & 47.83 & 69.05 & 84.95 & 90.25 & 55.12 \\
\midrule
\multicolumn{13}{l}{\textit{Trained on RSTPReid}} \\
IRRA (CVPR'23)~\cite{jiang2023cross} & 32.80 & 55.26 & 65.81 & 30.29 & 32.30 & 49.67 & 57.80 & 20.54 & 60.20 & 81.30 & 88.20 & 47.17 \\
TBPS-CLIP (AAAI'24)~\cite{cao2024empirical} & 28.80 & 48.70 & 58.67 & 26.12 & 36.34 & 53.09 & 61.08 & 22.75 & 61.95 & 83.55 & 88.75 & 48.26 \\
RDE (CVPR'24)~\cite{qin2024noisy} & 36.94 & 58.22 & 67.58 & 33.65 & 42.17 & 58.32 & 65.49 & 26.37 & 65.35 & 83.95 & 89.90 & 50.88 \\
ICL (CVPR'25)~\cite{qin2025human} & 41.31 & 61.86 & 70.31 & 36.78 & 45.93 & 62.70 & 68.80 & 28.89 & 67.70 & 86.05 & \underline{91.75} & 52.62 \\
ICL + THI (CVPR'25)~\cite{qin2025human} & 47.35 & 61.45 & 70.34 & 38.91 & 50.52 & 61.56 & 68.57 & \underline{29.26} & 70.55 & 85.95 & 91.65 & \underline{53.68} \\
CECA (CVPR'26)~\cite{zou2026tackling} & 41.63 & 59.02 & 66.70 & 26.74 & 43.65 & 60.26 & 67.81 & 29.18 & \underline{71.40} & \underline{88.30} & \textbf{93.35} & 52.07 \\
Zero-shot VLM reranker & \underline{64.15} & \underline{79.66} & \underline{84.83} & \underline{53.03} & \underline{53.59} & \underline{70.16} & \underline{75.91} & 29.20 & 61.15 & 83.90 & 90.55 & 45.72 \\
\midrule
\oursgreen \textbf{VLIR (ours)} & \textbf{66.24} & \textbf{80.44} & \textbf{84.96} & \textbf{58.27} & \textbf{61.20} & \textbf{71.69} & \textbf{76.23} & \textbf{38.81} & \textbf{77.55} & \textbf{88.65} & \textbf{93.35} & \textbf{67.95} \\
\midrule
\oursgreen \textbf{VLIR, $\alpha=0$ (ours)} & 67.74 & 81.30 & 85.30 & 59.17 & 62.09 & 73.32 & 77.48 & 38.94 & 75.75 & 88.45 & 92.85 & 67.06 \\
\oursgreen \textbf{VLIR, $\alpha=g=0$ (ours)} & 67.74 & 81.68 & 85.74 & 57.78 & 62.09 & 74.37 & 78.58 & 36.79 & 75.75 & 89.45 & 93.70 & 61.87 \\
\bottomrule
\end{tabularx}
\end{table*}

\begin{table}[t]
\centering
\caption{Cost and accuracy when the VLM scores only the retriever's top $m$ candidates. Time: median GPU seconds per
description over 64 test descriptions on one A100 for scoring the $m$ candidates of CUHK-PEDES. W/o propagation: the
pooling runs only among the scored candidates, and the unscored ones keep the retriever order below them. $^\ast$ICL measured this mean time on its own hardware.}
\label{tab:efficiency}
\footnotesize
\tablestyle
\setlength{\tabcolsep}{1.6pt}
\begin{tabularx}{\linewidth}{l|c|c|YY|YY|YY}
\toprule
& & & \multicolumn{2}{c|}{CUHK} & \multicolumn{2}{c|}{ICFG} & \multicolumn{2}{c}{RSTP} \\
\cmidrule{4-5}\cmidrule{6-7}\cmidrule(r){8-9}
Method & $m$ & Time & R@1 & mAP & R@1 & mAP & R@1 & mAP \\
\midrule
\ours \textbf{VLM reranker} & 100 & 5.86 & 81.68 & 74.58 & 73.45 & 47.83 & 75.75 & 61.87 \\
\midrule
\ours \textbf{Identity-cond.} & 100 & 5.86 & 83.77 & 82.46 & 75.56 & 51.66 & 77.55 & 67.95 \\
\ours \textbf{Identity-cond.} & 50 & 2.94 & 83.53 & 82.02 & 75.37 & 49.88 & 77.70 & 66.60 \\
\ours \textbf{Identity-cond.} & 20 & 1.20 & 83.30 & 81.55 & 74.92 & 49.86 & 76.75 & 64.90 \\
\ours \textbf{Identity-cond.} & 10 & 0.62 & 82.85 & 81.14 & 74.35 & 51.10 & 76.05 & 64.67 \\
\ours \textbf{Identity-cond.} & 5 & 0.34 & 82.15 & 80.53 & 73.58 & 51.97 & 74.85 & 65.65 \\
\midrule
\ours \textbf{w/o propagation} & 50 & 2.94 & 83.53 & 81.05 & 75.37 & 48.37 & 77.70 & 65.84 \\
\ours \textbf{w/o propagation} & 20 & 1.20 & 83.30 & 78.27 & 74.92 & 43.88 & 76.75 & 61.73 \\
\ours \textbf{w/o propagation} & 10 & 0.62 & 82.85 & 75.16 & 74.35 & 41.59 & 76.05 & 57.89 \\
\ours \textbf{w/o propagation} & 5 & 0.34 & 82.15 & 71.46 & 73.58 & 40.58 & 74.85 & 53.92 \\
\midrule
ICL + THI~\cite{qin2025human} & -- & 0.25$^\ast$ & 77.91 & 69.13 & 69.02 & 41.21 & 70.55 & 53.68 \\
\bottomrule
\end{tabularx}
\end{table}

\begin{table*}[t]
\centering
\caption{The identity loss on the retriever alone. A linear head on the frozen image features of RDE is trained with
$\mathcal{L}_{\mathrm{id}}$, and the pooling ranks RDE's scores by the pooled score alone. $\mathcal{L}_{\mathrm{id}}$: whether
the identity source is trained with the identity loss.}
\label{tab:retriever-head}
\footnotesize
\tablestyle
\setlength{\tabcolsep}{3.0pt}
\begin{tabularx}{\linewidth}{l|l|l|c|YYY|YYY|YYY}
\toprule
& & & & \multicolumn{3}{c|}{CUHK-PEDES} & \multicolumn{3}{c|}{ICFG-PEDES} & \multicolumn{3}{c}{RSTPReid} \\
\cmidrule{5-7}\cmidrule{8-10}\cmidrule(r){11-13}
Scores & Rule & Identity & $\mathcal{L}_{\mathrm{id}}$ & R@1 & mAP & mINP & R@1 & mAP & mINP & R@1 & mAP & mINP \\
\midrule
RDE & None & -- & -- & 75.84 & 67.52 & 51.42 & 67.68 & 40.04 & 7.85 & 65.00 & 50.85 & 28.07 \\
RDE & Pooling & RDE features & \xmark & 75.84 & 75.49 & 68.22 & 67.68 & 47.99 & 10.61 & 65.00 & 59.35 & 39.93 \\
RDE & Pooling & identity head on RDE features & \cmark & 75.84 & 77.20 & 72.18 & 67.68 & 50.49 & 11.73 & 65.00 & 63.00 & 46.78 \\
RDE & Pooling & VLM identity head & \cmark & 75.84 & 77.62 & 73.51 & 67.68 & 51.21 & 12.08 & 65.00 & 63.59 & 48.50 \\
\midrule
VLM reranker & Pooling & VLM identity head & \cmark & 81.68 & 82.20 & 77.08 & 73.45 & 53.71 & 12.18 & 75.75 & 70.84 & 52.67 \\
\bottomrule
\end{tabularx}
\end{table*}

\begin{table*}[t]
\centering
\caption{Re-ranking rules on the fused scores $\tilde{s}$ when the VLM scores all 100 candidates or, as in the efficient
variant, only the top 10. Pooling ranks by the pooled score alone. RDE: image features of RDE. VLM head: identity head of
the VLM. CPU: median milliseconds per description on CUHK-PEDES with the identity head.}
\label{tab:rerank}
\footnotesize
\tablestyle
\setlength{\tabcolsep}{2.2pt}
\begin{tabularx}{\linewidth}{ll|c|YY|YY|YY|YY|YY|YY}
\toprule
& & & \multicolumn{6}{c|}{The VLM scores all 100} & \multicolumn{6}{c}{The VLM scores the top 10} \\
\cmidrule{4-9}\cmidrule(r){10-15}
& & & \multicolumn{2}{c|}{CUHK-PEDES} & \multicolumn{2}{c|}{ICFG-PEDES} & \multicolumn{2}{c|}{RSTPReid}
& \multicolumn{2}{c|}{CUHK-PEDES} & \multicolumn{2}{c|}{ICFG-PEDES} & \multicolumn{2}{c}{RSTPReid} \\
\cmidrule{4-5}\cmidrule{6-7}\cmidrule{8-9}\cmidrule{10-11}\cmidrule{12-13}\cmidrule(r){14-15}
Rule & Identity & CPU & R@1 & mAP & R@1 & mAP & R@1 & mAP & R@1 & mAP & R@1 & mAP & R@1 & mAP \\
\midrule
\multicolumn{2}{l|}{Independent ranking} & -- & 83.77 & 76.01 & 75.56 & 48.11 & 77.55 & 63.19 & 82.85 & 72.80 & 74.35 & 41.31 & 76.05 & 56.57 \\
\midrule
k-reciprocal & RDE & -- & 83.74 & 81.77 & 75.48 & 52.50 & 77.55 & 69.65 & 82.85 & 79.90 & 74.23 & 49.96 & 75.85 & 66.74 \\
GCR & RDE & -- & 83.77 & 81.32 & 75.18 & 51.92 & 76.55 & 69.10 & 82.88 & 79.71 & 72.08 & 49.22 & 71.05 & 65.25 \\
Pooling & RDE & -- & 83.77 & 81.84 & 75.56 & 51.94 & 77.55 & 68.61 & 82.85 & 80.70 & 74.35 & 50.46 & 76.05 & 65.95 \\
\midrule
k-reciprocal & VLM head & 10.34 & 83.77 & 83.16 & 75.55 & 54.37 & 77.55 & 72.37 & 82.85 & 81.74 & 74.31 & 53.00 & 76.00 & 70.46 \\
Pooling & VLM head & 0.28 & 83.77 & 83.54 & 75.56 & 54.28 & 77.55 & 71.86 & 82.85 & 82.54 & 74.35 & 53.53 & 76.05 & 70.27 \\
\bottomrule
\end{tabularx}
\end{table*}

\noindent\textbf{Cross-dataset evaluation.}
\Cref{tab:cross-full} extends \cref{tab:cross} with R@5, R@10, the in-domain columns and three more published methods.
The VLM reranker alone outperforms the best published result of \cref{tab:cross-full} in all 24 cross-dataset cells.
ICL~\cite{qin2025human} fine-tunes its VLM once, on data from the training sets of all four of its benchmarks.
In contrast, each of our cross-dataset models is fine-tuned only on the source benchmark.
ICFG-PEDES and RSTPReid both take their images from MSMT17~\cite{wei2018person}, so some test images of each are in the training set of the other, 365 of 1,000 for RSTPReid and 1,730 of 19,848 for ICFG-PEDES.
All methods share this overlap under the standard protocol, whereas the four settings that involve CUHK-PEDES have no such overlap.
To test the effect of this overlap, we split the test descriptions by whether a test image of their person is also in the source's training set.
For descriptions without such an image, VLIR exceeds RDE by 20.62 and 12.64 points of mAP on RSTPReid and ICFG-PEDES, and the pooling alone raises the mAP of the VLM reranker by 4.25 and 2.13 points.
For descriptions with such an image, VLIR exceeds RDE by 20.02 and 12.39 points, and the pooling alone adds 3.83 and 2.16 points.
Thus, neither gain relies on the overlap.

\noindent\textbf{Efficiency.}
\Cref{tab:efficiency} lists R@1 and mAP of the efficient variant for every $m$ of \cref{fig:efficiency}.
Every $m$ uses the hyperparameters of VLIR, selected with all 100 candidates scored.
For each $m$, $\zeta$ in \cref{eq:fusion} standardizes both scores over the $m$ scored candidates.
On ICFG-PEDES and RSTPReid, scoring the top $m$ candidates takes 0.35, 0.66, 1.26, 3.04 and 6.02\,s and 0.35, 0.63, 1.24, 3.02 and 5.95\,s for $m=5$, 10, 20, 50 and 100.
On these benchmarks, ICL with THI takes 0.28 and 0.31\,s on its own hardware.
By the bound of \cref{sec:readout}, an unscored candidate never passes the top candidate, so R@1 is the same with and without propagation.
The unscored candidates share one fused score, so the pooled score orders them among themselves for any $g>0$.
With the selected $g$ of 0.5 on ICFG-PEDES and RSTPReid, the pooled score weighs little for the scored candidates, so a small $m$, which leaves most candidates unscored, ranks more candidates by identity and raises mAP.
Thus, on these benchmarks, the mAP in \cref{fig:efficiency} decreases and then increases as $m$ grows.

\noindent\textbf{The identity loss on the retriever alone.}
To apply identity association to the retriever alone, we train a linear head of the form of \cref{sec:identity} on the frozen image features of the released RDE, with $\mathcal{L}_{\mathrm{id}}$ on the training groups of \cref{sec:groups}, and select its learning rate and number of epochs on validation data.
The pooling then ranks RDE's own scores.
\Cref{tab:retriever-head} shows that the linear head raises the mAP of the pooling over RDE's own features by 1.71, 2.51 and 3.65 points.
With the pooling and this identity head, the mAP of RDE rises by 9.67--12.15 points at the same R@1 and exceeds that of every published method without ReID-domain pre-training in \cref{tab:main}.
The VLM reranker with the pooling and its own identity head still leads RDE with the pooling and the linear head by 5.77--10.75 points of R@1 and 3.21--7.84 points of mAP.
On RDE's scores and with the $\theta$ and $\tau$ of the VLM reranker, the identity head of the VLM gives a higher mAP and mINP than the linear head on all three benchmarks.
In image-to-image retrieval of the same person over the whole test gallery, the identity head of the VLM also reaches a higher mAP than the linear head by 1.09, 2.75 and 1.83 points.

\noindent\textbf{Transfer of the identity head to k-reciprocal re-ranking.}
To test whether the identity head transfers to another re-ranking rule, \cref{tab:rerank} applies k-reciprocal re-ranking~\cite{zhong2017re} to the fused scores $\tilde{s}$ with either the image features of RDE or the identity head, and compares it with GCR~\cite{zhang2022graph} and the pooling.
We adapt k-reciprocal re-ranking and GCR to TIPR on the graph of each description and its top 100 candidates.
k-reciprocal re-ranking refines the ranking with the k-reciprocal neighbor sets of the candidates, which we compute from the identity source following the official implementation~\cite{zhong2017re}.
GCR propagates the RDE features of the description and its candidates over their similarity graph, so it cannot use the identity head, which embeds only images.
We use only the global graph of GCR, since its cross-camera graph needs camera labels, which CUHK-PEDES does not provide for every image and the TIPR methods in \cref{tab:main} do not use.
Replacing the image features of RDE with the identity head raises the mAP of k-reciprocal re-ranking by 1.39--2.72 points when the VLM scores all 100 candidates and by 1.84--3.72 points when it scores only the top 10.
With the identity head, k-reciprocal re-ranking and the pooling each reach a higher mAP than every rule with the image features of RDE in both settings, GCR included.
The pooling keeps the top-ranked candidate by construction, whereas k-reciprocal re-ranking and GCR can lower R@1 by up to 1.07 and 2.90 points on the scores of RDE in \cref{tab:main}.
The pooling also runs 37 times faster than k-reciprocal re-ranking with the identity head on CUHK-PEDES, as the CPU times in \cref{tab:rerank} show.
On ICFG-PEDES and RSTPReid, where the tuning selects larger neighborhoods for k-reciprocal re-ranking, the pooling runs 78 and 50 times faster.

\begin{table}[t]
\centering
\caption{Ablation of the fine-tuning recipe on VLIR, the identity-conditioned ranking tuned on validation data, and on
the match score (Match) as in \cref{tab:ablation}. 3 vis.\ blocks: LoRA on 3 vision blocks. Top-100 pos.: positives
from the top 100. The model w/o $\mathcal{L}_{\mathrm{id}}$ pools with its mean visual token.}
\label{tab:ablation-full}
\footnotesize
\tablestyle
\setlength{\tabcolsep}{1.5pt}
\begin{tabularx}{\linewidth}{l|YYYY|YYYY}
\toprule
& \multicolumn{4}{c|}{CUHK-PEDES} & \multicolumn{4}{c}{RSTPReid} \\
\cmidrule{2-5}\cmidrule(r){6-9}
& \multicolumn{2}{c}{VLIR} & \multicolumn{2}{c|}{Match} & \multicolumn{2}{c}{VLIR} & \multicolumn{2}{c}{Match} \\
\cmidrule(r){2-3}\cmidrule(l){4-5}\cmidrule(r){6-7}\cmidrule(lr){8-9}
Model & R@1 & mAP & R@1 & mAP & R@1 & mAP & R@1 & mAP \\
\midrule
Zero-shot & -- & -- & 65.30 & 57.16 & -- & -- & 61.15 & 45.72 \\
\midrule
\ours \textbf{Final} & 83.77 & 82.46 & 81.68 & 74.58 & 77.55 & 67.95 & 75.75 & 61.87 \\
w/o $\mathcal{L}_{\mathrm{rank}}$ & 83.01 & 81.26 & 80.34 & 75.40 & 76.70 & 65.33 & 73.45 & 62.56 \\
w/o $\mathcal{L}_{\mathrm{point}}$ & 83.22 & 81.76 & 82.03 & 73.02 & 76.90 & 67.97 & 75.80 & 58.79 \\
w/o $\mathcal{L}_{\mathrm{id}}$ & 83.15 & 78.13 & 81.47 & 74.20 & 75.35 & 62.79 & 74.50 & 60.83 \\
3 vis.\ blocks & 82.83 & 81.27 & 79.91 & 72.26 & 75.70 & 65.81 & 72.45 & 58.37 \\
Top-100 pos. & 82.93 & 81.51 & 80.52 & 73.55 & 75.00 & 66.36 & 68.10 & 55.75 \\
\bottomrule
\end{tabularx}
\end{table}

\noindent\textbf{Ablation with VLIR.}
\Cref{tab:ablation-full} adds VLIR to the models of \cref{tab:ablation}.
With the final recipe, VLIR reaches the highest R@1 on both benchmarks and the highest mAP on CUHK-PEDES.
The fusion and the pooling recover much of what a weaker match score loses.
On RSTPReid, for example, positives from the top 100 lower the R@1 of the match score by 7.65 points but that of VLIR by only 2.55 points.

\noindent\textbf{Joint versus separate training.}
To test whether the identity head benefits from being trained together with the match score, we also train it separately, after a fine-tuning run for matching alone.
We keep the model w/o $\mathcal{L}_{\mathrm{id}}$ of \cref{tab:ablation-full} frozen, train a linear head of the form of \cref{sec:identity} on its mean visual token with $\mathcal{L}_{\mathrm{id}}$ on the training groups of \cref{sec:groups}, and select its learning rate, its number of epochs, $\theta$, $\tau$, $\alpha$ and $g$ on validation data.
VLIR leads the frozen model with the separately trained head by 0.62 and 2.20 points of R@1 and 1.46 and 2.03 points of mAP on CUHK-PEDES and RSTPReid.
Keeping the scores, $\alpha$ and $g$ of the jointly trained model fixed and replacing its identity embeddings, $\theta$ and $\tau$ with those of the separately trained head lowers the mAP of VLIR by 0.59 and 1.30 points.
In image-to-image retrieval of the same person over the whole test gallery, the separately trained head also reaches a lower mAP than the jointly trained head, by 3.69 and 9.86 points.
The identity loss is thus more effective during fine-tuning, where it also shapes the visual tokens, than on frozen visual tokens afterwards.

\begin{table*}[t]
\centering
\caption{The gallery without each description's source image, with the hyperparameters of \cref{sec:setup}. RDE is the
released checkpoint, and the other rankings rerank its top 100 in this gallery with the fine-tuned VLM of \cref{tab:main}.
The best-view oracle gives every view of the described person the score of its best-matching view and uses the test labels.}
\label{tab:source-removed}
\footnotesize
\tablestyle
\setlength{\tabcolsep}{3pt}
\begin{tabularx}{\linewidth}{l|YYY|YYY|YYY}
\toprule
& \multicolumn{3}{c|}{CUHK-PEDES} & \multicolumn{3}{c|}{ICFG-PEDES} & \multicolumn{3}{c}{RSTPReid} \\
\cmidrule{2-4}\cmidrule{5-7}\cmidrule(r){8-10}
Ranking & R@1 & R@5 & mAP & R@1 & R@5 & mAP & R@1 & R@5 & mAP \\
\midrule
RDE~\cite{qin2024noisy} & 60.42 & 78.05 & 58.89 & 60.99 & 76.70 & 37.67 & 53.45 & 74.15 & 44.86 \\
VLM reranker alone & 67.48 & 82.84 & 66.82 & 68.15 & 81.01 & 45.71 & 66.70 & 83.90 & 56.70 \\
Independent ranking & 69.13 & 84.09 & 68.21 & 69.40 & 81.59 & 45.88 & 67.15 & 83.80 & 57.69 \\
Identity-conditioned ranking & 69.13 & 81.38 & 71.78 & 69.40 & 80.45 & 49.19 & 67.15 & 82.20 & 61.54 \\
\midrule
Best-view oracle & 69.13 & 84.09 & 75.65 & 69.41 & 81.59 & 56.67 & 67.15 & 83.80 & 71.98 \\
\bottomrule
\end{tabularx}
\end{table*}

\begin{table*}[t]
\centering
\caption{Three fine-tuning runs of the final recipe per dataset, each with its hyperparameters selected on its own validation
data or folds. Each entry gives the mean and sample standard deviation of the three runs. \Cref{tab:main} reports the results of seed 0.}
\label{tab:seeds}
\footnotesize
\tablestyle
\setlength{\tabcolsep}{3pt}
\begin{tabularx}{\linewidth}{ll|YYYYY}
\toprule
Dataset & Ranking & R@1 & R@5 & R@10 & mAP & mINP \\
\midrule
CUHK-PEDES & VLM reranker alone & 81.40\,$\pm$\,0.25 & 92.92\,$\pm$\,0.15 & 95.88\,$\pm$\,0.05 & 74.54\,$\pm$\,0.18 & 61.08\,$\pm$\,0.21 \\
 & Independent ranking & 83.31\,$\pm$\,0.48 & 93.76\,$\pm$\,0.08 & 96.37\,$\pm$\,0.11 & 75.93\,$\pm$\,0.09 & 62.55\,$\pm$\,0.15 \\
 & Identity-conditioned ranking & 83.31\,$\pm$\,0.48 & 92.60\,$\pm$\,0.53 & 95.71\,$\pm$\,0.24 & 81.67\,$\pm$\,0.68 & 74.27\,$\pm$\,1.20 \\
\midrule
ICFG-PEDES & VLM reranker alone & 73.38\,$\pm$\,0.06 & 85.30\,$\pm$\,0.07 & 89.37\,$\pm$\,0.17 & 47.77\,$\pm$\,0.07 & 10.38\,$\pm$\,0.01 \\
 & Independent ranking & 75.35\,$\pm$\,0.19 & 86.28\,$\pm$\,0.14 & 89.81\,$\pm$\,0.07 & 48.07\,$\pm$\,0.04 & 10.49\,$\pm$\,0.01 \\
 & Identity-conditioned ranking & 75.35\,$\pm$\,0.19 & 85.32\,$\pm$\,0.09 & 88.90\,$\pm$\,0.05 & 51.61\,$\pm$\,0.05 & 11.85\,$\pm$\,0.01 \\
\midrule
RSTPReid & VLM reranker alone & 75.03\,$\pm$\,0.73 & 89.10\,$\pm$\,0.52 & 93.47\,$\pm$\,0.23 & 61.32\,$\pm$\,0.48 & 37.54\,$\pm$\,0.41 \\
 & Independent ranking & 76.77\,$\pm$\,0.70 & 89.82\,$\pm$\,0.55 & 93.78\,$\pm$\,0.49 & 62.53\,$\pm$\,0.62 & 38.42\,$\pm$\,0.92 \\
 & Identity-conditioned ranking & 76.77\,$\pm$\,0.70 & 88.93\,$\pm$\,0.33 & 92.92\,$\pm$\,0.38 & 67.39\,$\pm$\,0.51 & 46.83\,$\pm$\,0.66 \\
\bottomrule
\end{tabularx}
\end{table*}

\noindent\textbf{Multi-image input.}
To test whether the VLM can relate each candidate to similar images in its input instead of through the identity head, we fine-tune a variant w/o $\mathcal{L}_{\mathrm{id}}$ that reads each candidate together with the two gallery images most similar to it under the retriever's image features.
As a control, the model w/o $\mathcal{L}_{\mathrm{id}}$ of \cref{tab:ablation-full} scores each candidate alone, and we add to its score the mean score of the two shortlisted images most similar to it.
Compared with this control, the multi-image input changes mAP by only $+0.92$ on CUHK-PEDES and $-0.86$ on RSTPReid.
Its mAP of 79.28 and 66.00 stays below the 82.20 and 70.84 that the pooling with the identity head reaches on the scores of the VLM reranker in \cref{tab:identity}.
Identity embeddings thus relate the candidates more effectively.
They also cost one embedding per gallery image, computed once offline, whereas the multi-image input triples the images that the VLM reads for every pair of description and candidate.

\begin{figure}[t]
  \centering
  \includegraphics[width=\linewidth]{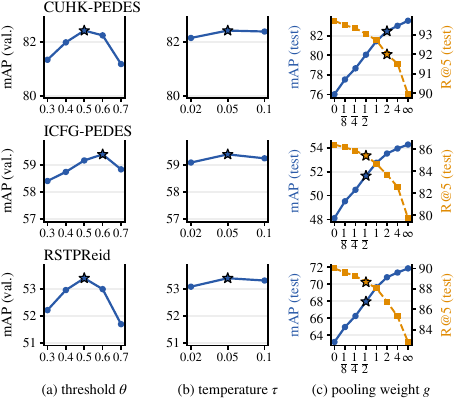}
  \caption{Hyperparameters of the pooling.
  (a, b) Validation mAP of ranking by the pooled score alone against $\theta$ at the selected $\tau$ and against $\tau$ at the selected $\theta$.
  (c) Test mAP (solid) and R@5 (dashed) of identity-conditioned ranking against $g$.
  Stars mark the values selected on the validation data.}
  \label{fig:parameters}
\end{figure}

\noindent\textbf{Hyperparameters of the pooling.}
\Cref{fig:parameters} shows the three hyperparameters of the pooling on each benchmark.
A low threshold propagates the score of the described person to look-alikes, and a high threshold stops it from reaching the other views of that person, so the validation mAP peaks at an intermediate $\theta$.
The temperature $\tau$ sets how sharply the weights switch at this threshold, and the validation mAP changes little across the values of $\tau$.
Over $\theta\in\{0.4,0.5,0.6\}$ and every $\tau$ of the grid, the validation mAP stays within 0.95, 1.24 and 1.01 points of the best value.
A larger $g$ raises mAP on every benchmark.
Since the pooling keeps the top candidate, a larger $g$ leaves R@5 unchanged when the top candidate is correct and can lower it only when the top candidate is already wrong.
The selected $g$ keeps 85.7, 57.5 and 54.9\% of the mAP gain of $g\to\infty$ at 45.7, 15.1 and 18.8\% of its R@5 loss.

\noindent\textbf{Without the source image.}
The test gallery of every benchmark contains the image that each description was written from, and this image typically shows all the described attributes.
To test whether the pooling depends on propagating the score of this image, \cref{tab:source-removed} removes it from the gallery of its description and keeps the hyperparameters of \cref{sec:setup}.
When the source image is in the top 100, RDE's 101st image takes its place without a VLM score, as in the efficient variant.
All descriptions are evaluated except the two of CUHK-PEDES whose person has no other gallery image.
Identity-conditioned ranking still raises the mAP of independent ranking on every benchmark and keeps its R@1 by construction, recovering 48.0, 30.6 and 26.9\% of the gain of the best-view oracle.
The gain of the pooling thus does not require the source image to remain in the gallery.

\noindent\textbf{Seed variation.}
\Cref{tab:seeds} reports three runs of the final recipe on each dataset, with fine-tuning seeds 0, 1 and 2.
In every run, the VLM reranker alone exceeds the best published R@1 and mAP without ReID-domain pre-training in \cref{tab:main}.
Identity-conditioned ranking also raises the mAP of independent ranking in every run, by 5.33--6.45, 3.53--3.55 and 4.76--5.01 points on CUHK-PEDES, ICFG-PEDES and RSTPReid.
On CUHK-PEDES, seeds 1 and 2 select $g=1$ instead of $g=2$.
Their identity-conditioned ranking is 1.2 points lower in mAP and 0.8--1.0 points higher in R@5 than that of seed 0, as the sweep of $g$ in \cref{fig:parameters} predicts.
Thus, the comparison with published methods and the gain of the pooling hold in all three runs.

\begin{table}[t]
\centering
\caption{Identity or background. Mean cosine of candidate pairs in the test shortlists for the identity head of the VLM
(Head) and RDE's own image features (RDE).
$>\theta$: share of pairs above the $\theta$ of the pooling under the identity head (\%). Last row: the probability that
a pair of row 2 has a higher cosine than a pair of row 3.}
\label{tab:identity-camera}
\footnotesize
\tablestyle
\setlength{\tabcolsep}{1.5pt}
\begin{tabularx}{\linewidth}{l|YYY|YYY}
\toprule
& \multicolumn{3}{c|}{ICFG-PEDES} & \multicolumn{3}{c}{RSTPReid} \\
\cmidrule{2-4}\cmidrule(r){5-7}
Pair & Head & RDE & $>\theta$ & Head & RDE & $>\theta$ \\
\midrule
Same person, same camera & 0.82 & 0.77 & 95.5 & 0.81 & 0.80 & 96.6 \\
Same person, other camera & 0.73 & 0.65 & 84.0 & 0.69 & 0.64 & 89.5 \\
Other person, same camera & 0.28 & 0.36 & 5.6 & 0.11 & 0.23 & 2.4 \\
Other person, other camera & 0.21 & 0.33 & 2.8 & 0.09 & 0.18 & 1.8 \\
\midrule
P(row 2 $>$ row 3) & 0.96 & 0.93 & -- & 0.98 & 0.96 & -- \\
\bottomrule
\end{tabularx}
\end{table}

\noindent\textbf{Identity or background.}
Views of the same person can be taken by the same camera, and such views largely share the background.
The identity head could then group images by camera rather than by person.
ICFG-PEDES and RSTPReid take their images from MSMT17, whose file names give the camera.
\Cref{tab:identity-camera} groups the candidate pairs in the test shortlists by person and camera, for 2,000 random descriptions of ICFG-PEDES and all 2,000 of RSTPReid.
For the identity head, another camera lowers the mean cosine of a pair of the same person by 0.09--0.12, whereas another person lowers it by 0.54--0.70.
The threshold $\theta$ of the pooling passes at least 84.0\% of the pairs of the same person under other cameras and at most 5.6\% of the pairs of other people under the same camera.
The identity head thus groups images mainly by person.
It separates the same person under another camera from other people under the same camera more reliably than RDE's features, with about half as many errors.

\section{Data and Ethics}
\label{sec:ethics}
All experiments use CUHK-PEDES~\cite{li2017person}, ICFG-PEDES~\cite{ding2021semantically} and RSTPReid~\cite{zhu2021dssl} with their official splits, as released by their authors.
We use them because they are the standard benchmarks of text-to-image person retrieval and allow comparison with prior work.
We did not seek ethics board review or individual consent for this study because we used only existing benchmark data and had no contact with the people depicted.
Text-to-image person retrieval can support search in camera footage but could also be misused to track people.
Safeguards against such misuse include consent-based use, access control, limited retention of images and audits of how a deployed system is used.

\end{document}